\pdfoutput=1
\documentclass{article}

\def\paperversion{camera} % review | camera | arxiv
\newif\ifreview \newif\ifarxiv
\def\versionreview{review}\def\versioncamera{camera}\def\versionarxiv{arxiv}
\ifx\paperversion\versionreview \reviewtrue \fi
\ifx\paperversion\versionarxiv \arxivtrue \fi
\ifx\paperversion\versioncamera \else \ifreview \else \ifarxiv \else
  \errmessage{Unknown \string\paperversion: use review, camera or arxiv} \fi \fi \fi

\usepackage{iclr2027_conference,times}
\ifreview \else \iclrfinalcopy \fi

\usepackage{amsmath,amsfonts,bm}

\def\eqref#1{equation~\ref{#1}}

\def\1{\bm{1}}

\DeclareMathAlphabet{\mathsfit}{\encodingdefault}{\sfdefault}{m}{sl}
\SetMathAlphabet{\mathsfit}{bold}{\encodingdefault}{\sfdefault}{bx}{n}

\usepackage[backref=page]{hyperref}
\usepackage{url}

\usepackage{enumitem}
\usepackage{graphicx}
\usepackage{amsmath}
\usepackage{amssymb}
\usepackage{booktabs}
\usepackage{multirow}
\usepackage{subcaption}
\usepackage[dvipsnames]{xcolor}
\usepackage{colortbl}
\usepackage{pifont}
\usepackage{xspace}
\usepackage{wrapfig}
\usepackage{nicematrix}
\usepackage{pgfplots}
\pgfplotsset{compat=1.16}
\usetikzlibrary{arrows.meta}
\usepackage{etoc}

\definecolor{linkblue}{RGB}{0,84,147}
\hypersetup{
  colorlinks=true,
  linkcolor=linkblue,
  citecolor=linkblue,
  urlcolor=linkblue,
}

\ifreview
\colorlet{rebuttal_color}{WildStrawberry}
\else
\definecolor{rebuttal_color}{RGB}{0,0,0}
\fi
\ifreview
\newcommand{\rebuttal}[1]{{\color{rebuttal_color}#1}}
\else
\newcommand{\rebuttal}[1]{{#1}}
\fi
\newcommand{\method}{CoMM-VL\xspace}

\graphicspath{{figs/}}

\title{Rethinking Multimodal (Mis)Alignment for Vision-Language Representation Learning}

\ifreview
\author{Anonymous authors \\
Paper under double-blind review}
\else
\author{\makebox[\dimexpr\textwidth-2\tabcolsep\relax][c]{Marc Lafon$^{1}$ \enspace Suhail Bashir$^{3,2}$} \\
\makebox[\dimexpr\textwidth-2\tabcolsep\relax][c]{\bfseries Jean-Philippe Thiran$^{2,4}$ \enspace Javiera Castillo Navarro$^{5}$ \enspace Benoit Dufumier$^{2,6}$} \\[4pt]
\makebox[\dimexpr\textwidth-2\tabcolsep\relax][c]{\normalfont $^{1}$valeo.ai \enspace $^{2}$EPFL \enspace $^{3}$Tampere University \enspace $^{4}$CHUV \enspace $^{5}$CEDRIC, CNAM \enspace $^{6}$NeuroSpin, CEA}}
\fi

\begin{document}

\maketitle
\ifarxiv \lhead{Preprint} \fi

\begin{abstract}
   
Vision-language models (VLMs) commonly learn by aligning image and text representations, achieving strong performance on zero-shot classification and image-text retrieval. However, this paradigm is sensitive to imperfect image-text correspondence and can overlook information that is complementary rather than shared across modalities. We investigate whether multimodal representation learning can provide a more robust alternative, while retaining strong cross-modal representations. \rebuttal{Recently, CoMM was proposed as a general multimodal framework that explicitly models different types of interactions across modalities: unique, redundant, and synergistic.}
For the first time, we systematically assess CoMM as a vision-language representation learner, studying its behavior across image-text alignment quality and pretraining scale. We find that CoMM is substantially more robust to misaligned pretraining pairs than alignment-based objectives such as CLIP, while learning strong visual and multimodal representations. At larger scale, however, CoMM lags behind CLIP on standard cross-modal tasks, revealing a trade-off between robustness to misalignment and efficient learning of explicit image-text alignment.
To bridge this gap, we introduce \textbf{CoMM-VL}, which augments CoMM's multimodal objective with an explicit image-text alignment loss within the same fused representation space. CoMM-VL substantially improves zero-shot classification and image-text retrieval over CoMM and outperforms established alignment-based VLMs, including CLIP \rebuttal{and} SigLIP, while \rebuttal{largely} preserving CoMM's robustness to misaligned data and strong multimodal representations. Across small- and large-scale vision-language datasets, these results show that explicit cross-modal alignment and multimodal interaction can be complementary rather than competing objectives. Code and pretrained weights will be open-sourced.

\end{abstract}

\section{Introduction}
\label{sec:intro}

Learning from multiple modalities is fundamental to human cognition: by seeing, smelling, touching, hearing, or tasting the world around us, we build knowledge about our environment and learn to understand and navigate it. Similarly, multimodal AI aims to integrate diverse data sources and capture their interactions to learn semantically meaningful representations. Vision-language models (VLMs), which combine visual and textual information, exemplify this paradigm. Models such as {\small CLIP}~\citep{radford2021learning} and {\small ALIGN}~\citep{jia2021scaling} showed that large-scale contrastive pretraining on image-text pairs can produce powerful representations that transfer to downstream tasks, notably zero-shot image classification and image-text retrieval. Their success has motivated alternative pretraining strategies, including image-text matching, multimodal masked modeling, and combinations of multimodal and unimodal objectives~\citep{mu2022slip,singh2022flava}.

Despite these differences, most VLMs rely on a fundamental assumption: \textbf{the semantic information relevant for learning is sufficiently \textit{shared} across modalities}. Cross-modal alignment objectives, like {\small CLIP}, explicitly encourage this shared information to be represented similarly. Yet this assumption is often violated in real-world data: a caption may describe only part of an image, while an image may contain information absent from its associated text. More generally, \textbf{modalities can provide complementary information that cannot be recovered from their counterparts}, such as patient history or clinical information that enrich the interpretation of a medical image.

{\small CoMM}~\citep{dufumier2024align} offers an alternative to conventional alignment-based contrastive VLMs. Rather than directly aligning image and text representations in a shared embedding space, {\small CoMM} uses a \textbf{fusion module that jointly processes the two modalities to produce a single multimodal representation}. Its objective encourages this fused representation to capture information redundantly shared across modalities while retaining modality-specific information, potentially making it less dependent on precise image-text correspondence. However, its behavior across alignment regimes and pretraining scales, as well as its performance on standard cross-modal tasks such as zero-shot classification and image-text retrieval, remain unexplored.

\begin{figure}[t]
    \centering
    \definecolor{f1clip}{HTML}{1A4A90}\definecolor{f1clipe}{HTML}{123566}
\definecolor{f1comm}{HTML}{7C1158}\definecolor{f1comme}{HTML}{4C0A35}
\definecolor{f1vl}{HTML}{208592}\definecolor{f1vle}{HTML}{0F5A63}
\definecolor{f1ink}{HTML}{222222}\definecolor{f1muted}{HTML}{6B6B6B}

\pgfplotsset{
    f1axis/.style={
        scale only axis, axis lines=left, clip=false,
        axis line style={-{Stealth[length=3.4pt, width=2.6pt]}, f1ink, line width=0.4pt},
        tick style={f1ink, line width=0.35pt}, major tick length=1.6pt,
        tick label style={font=\scriptsize, text=f1ink},
        label style={font=\scriptsize, text=f1ink},
        grid=major, major grid style={black!10, line width=0.3pt},
        every axis plot/.append style={line width=0.5pt},
    },
}

\begin{tikzpicture}
\begin{axis}[f1axis, name=p0,
    width=5.02cm, height=2.00cm,
    xmin=-0.42, xmax=2.42,
    ymin=8.26, ymax=47.58,
    xtick={0,1,2},
    ylabel={Retrieval}, ylabel style={yshift=-4pt},
    xticklabels={}]
    \addplot[f1clipe, line width=0.45pt, mark=*, mark size=1.5pt, mark options={fill=f1clip, draw=f1clipe, line width=0.4pt}] coordinates {(0,12.313) (1,24.021) (2,33.593)};
    \addplot[f1comme, line width=0.45pt, mark=*, mark size=1.5pt, mark options={fill=f1comm, draw=f1comme, line width=0.4pt}] coordinates {(0,20.449) (1,31.372) (2,32.857)};
    \addplot[f1vle, line width=0.45pt, mark=*, mark size=1.5pt, mark options={fill=f1vl, draw=f1vle, line width=0.4pt}] coordinates {(0,21.486) (1,36.480) (2,43.521)};
\end{axis}

\begin{axis}[f1axis, name=p1,
    width=5.02cm, height=2.00cm,
    at={(p0.below south west)}, anchor=north west, yshift=-0.24cm,
    xmin=-0.42, xmax=2.42,
    ymin=55.23, ymax=63.52,
    xtick={0,1,2},
    ylabel={Multimodal probe}, ylabel style={yshift=-4pt},
    xticklabels={Low,Medium,High},
    xlabel={CC12M alignment splits}, xlabel style={yshift=3.2pt}]
    \addplot[f1clipe, line width=0.45pt, mark=*, mark size=1.5pt, mark options={fill=f1clip, draw=f1clipe, line width=0.4pt}] coordinates {(0,56.081) (1,57.576) (2,58.832)};
    \addplot[f1comme, line width=0.45pt, mark=*, mark size=1.5pt, mark options={fill=f1comm, draw=f1comme, line width=0.4pt}] coordinates {(0,59.592) (1,61.464) (2,61.018)};
    \addplot[f1vle, line width=0.45pt, mark=*, mark size=1.5pt, mark options={fill=f1vl, draw=f1vle, line width=0.4pt}] coordinates {(0,59.790) (1,61.829) (2,62.662)};
\end{axis}

\begin{axis}[f1axis, name=bars,
    at={(p1.south east)}, anchor=south west, xshift=0.88cm,
    width=6.13cm, height=3.83cm,
    ybar, bar width=12.0pt,
    ymin=30, ymax=82.0,
    ytick={30,40,50,60,70,80},
    symbolic x coords={g0, g1, g2}, xtick=data,
    xticklabels={Cross-modal, Multimodal probe, Visual probe},
    x tick label style={font=\scriptsize, align=center, yshift=-1pt},
    ylabel={Score}, ylabel style={yshift=-4pt},
    xlabel={At scale on LAION-COCO}, xlabel style={yshift=5pt},
    enlarge x limits=0.32]
    \addplot[fill=f1clip, draw=f1clipe, line width=0.4pt, bar shift=-14.00pt] coordinates {(g0,64.768) (g1,66.464) (g2,74.966)};
    \addplot[fill=f1comm, draw=f1comme, line width=0.4pt, bar shift=0.00pt] coordinates {(g0,46.293) (g1,67.176) (g2,73.692)};
    \addplot[fill=f1vl, draw=f1vle, line width=0.4pt, bar shift=14.00pt] coordinates {(g0,66.372) (g1,66.971) (g2,75.700)};
    \draw[-{Stealth[length=3.2pt, width=2.6pt]}, f1ink, line width=0.8pt] ([xshift=0.00pt]axis cs:g0,46.293) -- ([xshift=0.00pt]axis cs:g0,66.372);
    \draw[f1muted, densely dotted, line width=0.4pt] ([xshift=0.00pt]axis cs:g0,66.372) -- ([xshift=8.00pt]axis cs:g0,66.372);
    \node[font=\scriptsize, text=f1ink, anchor=south, inner sep=1.5pt] at ([xshift=0.00pt]axis cs:g0,66.372) {$+20$};
\end{axis}

\node[anchor=south, font=\scriptsize, text=f1ink, inner sep=0pt, yshift=16.0pt] at (bars.north)
    {\tikz[baseline={2.30pt-0.74ex}]{\draw[fill=f1clip, draw=f1clipe, line width=0.4pt, rounded corners=0.2pt] (0,0) rectangle (4.60pt,4.60pt);}~CLIP\hspace{9pt}\tikz[baseline={2.30pt-0.74ex}]{\draw[fill=f1comm, draw=f1comme, line width=0.4pt, rounded corners=0.2pt] (0,0) rectangle (4.60pt,4.60pt);}~CoMM\hspace{9pt}\tikz[baseline={2.30pt-0.74ex}]{\draw[fill=f1vl, draw=f1vle, line width=0.4pt, rounded corners=0.2pt] (0,0) rectangle (4.60pt,4.60pt);}~CoMM-VL};
\end{tikzpicture}
    \caption{\textbf{Motivation for \method{}.} Left: as image-text correspondence decreases on {\small CC12M}, alignment-based {\small CLIP} degrades substantially, whereas {\small CoMM} remains more robust across retrieval and multimodal evaluation. Right: when scaling to {\small LAION-COCO}, {\small CoMM} remains competitive on multimodal and visual representations but trails {\small CLIP} on cross-modal tasks. \method{} addresses this trade-off, retaining {\small CoMM}'s robustness while recovering strong cross-modal alignment.}
    \label{fig:teaser}
\end{figure}
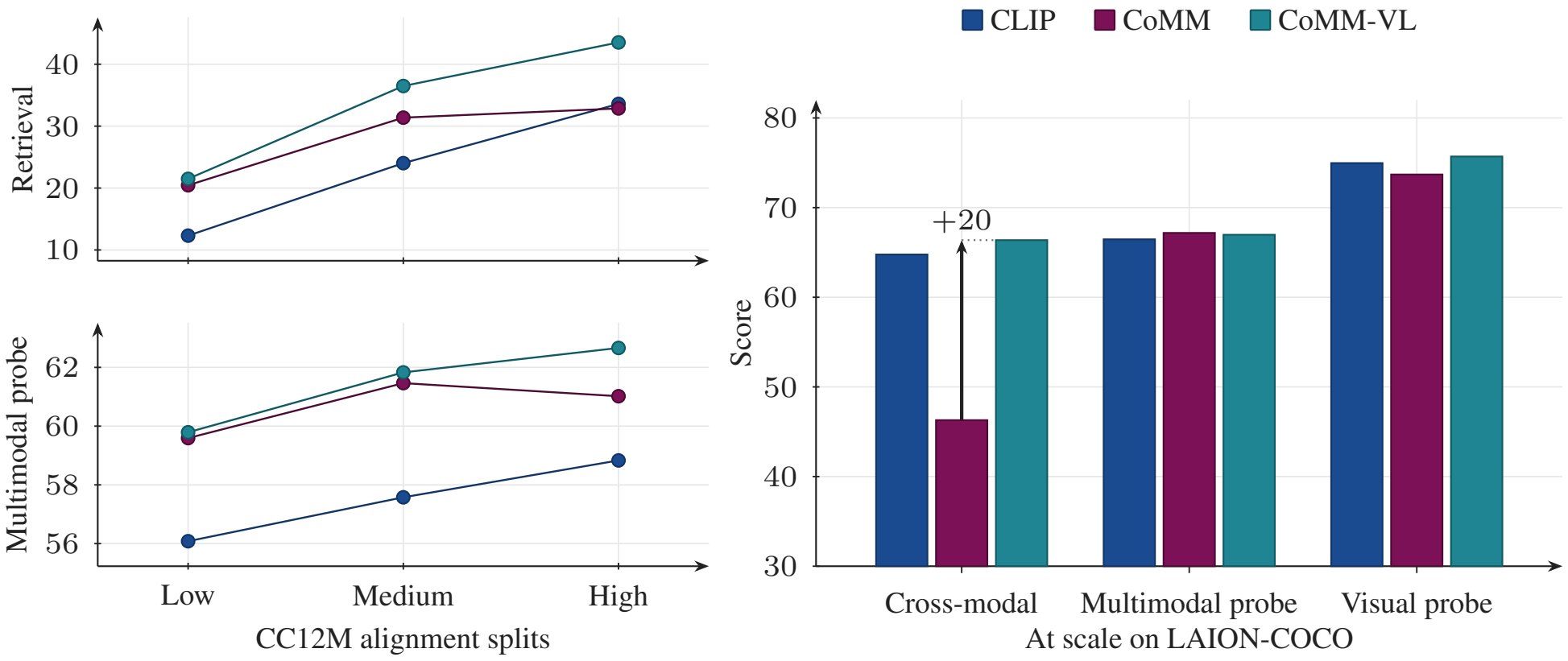

To investigate the trade-off between robustness to imperfect image-text alignment and the ability to learn strongly aligned cross-modal representations, we study how these models behave as alignment quality and pretraining scale vary. Using {\small CC12M}~\citep{cc12m}, we partition image-text pairs by \rebuttal{image-text similarity, used as a proxy for} alignment quality\rebuttal{,} and find that alignment-based models, like {\small CLIP}, degrade substantially as correspondence decreases, whereas {\small CoMM} remains markedly more robust across retrieval and multimodal evaluation (\autoref{fig:teaser}, left). Scaling to the larger {\small  LAION-COCO} dataset~\citep{schuhmann2022laioncoco}, {\small CoMM} remains competitive on multimodal and visual representations but substantially trails {\small CLIP} on zero-shot classification and image-text retrieval (\autoref{fig:teaser}, right). We hypothesize that {\small CoMM} recovers redundant cross-modal information, but learns explicitly aligned representations more slowly because alignment emerges only indirectly through multimodal interactions.

Motivated by these observations, we introduce \textbf{\method{}}, which complements {\small CoMM}'s multimodal objective with explicit image-text alignment of the image-only and text-only representations produced in the same fusion space. As shown in \autoref{fig:teaser}, {\small\method{}} retains {\small CoMM}'s robustness to weak alignment and strong visual and multimodal representations while closing the gap with {\small CLIP} on cross-modal tasks. We evaluate these models under a broad and controlled protocol, varying image-text alignment quality while keeping the pretraining setting fixed, scaling from {\small CC12M} to {\small LAION-COCO}, and assessing cross-modal, multimodal, and visual representation quality, as well as transfer to a large language model. Together, these experiments show that multimodal interaction and explicit cross-modal alignment can be complementary rather than competing objectives.\\[1pt]

We summarize our contributions as follows:
\begin{itemize}[leftmargin=2.5em, itemsep=0pt]
\item We study how image-text alignment quality affects vision-language pretraining, showing that {\small CoMM} is substantially more robust than alignment-based models to misaligned training pairs.
\item We evaluate {\small CoMM} on standard cross-modal tasks and across pretraining scales, from {\small CC12M} to {\small LAION-COCO}, revealing a trade-off: {\small CoMM} learns strong multimodal and visual representations but acquires explicit cross-modal alignment less efficiently than {\small CLIP}.
\item We introduce \textbf{\method{}}, which combines {\small CoMM}'s multimodal interaction objective with explicit image-text alignment, improving zero-shot classification and retrieval while \rebuttal{largely} preserving its robustness and multimodal representation quality.
\end{itemize}

\section{Related Work}
\label{sec:related}

{\noindent
\textbf{Vision-Language models.}
Vision-Language Models (VLMs) combine visual and textual information to learn representations that support a wide range of tasks, including zero-shot image classification, image-text retrieval, and visual question answering (VQA)~\citep{radford2021learning, 2019vilbert, li2022blip}. The success of cross-modal contrastive learning with models such as {\small CLIP}~\citep{radford2021learning} and {\small ALIGN}~\citep{jia2021scaling} established image-text alignment as a central paradigm for VLM pretraining.
Subsequent approaches have explored both alternative alignment objectives and additional sources of supervision. {\small SigLIP}~\citep{zhai2023sigmoid}, for example, replaces {\small CLIP}'s softmax-based contrastive objective with a pairwise sigmoid loss. More recent approaches such as {\small SigLIP2}~\citep{tschannen2025siglip2} and {\small TIPS}~\citep{maninis2025tips} further combine image-text alignment with complementary objectives, including self-supervised visual learning and captioning, to improve the quality and transferability of the learned representations. Despite these advances, VLMs remain strongly dependent on the correspondence between the visual and textual modalities, which are typically paired at scale using web-scraped data.
}

{\noindent
\textbf{Dealing with data misalignment.}
Web-scraped image-text datasets inevitably contain noisy, incomplete, or weakly aligned pairs, which can compromise cross-modal supervision. A common response has been to improve the quality of the training data through filtering and curation. For example, {\small BLIP}~\citep{li2022blip} introduces a caption filtering mechanism (CapFilt) to remove poorly aligned image-text pairs, while other approaches construct or curate datasets to improve image-text correspondence~\citep{schuhmann2022laion, nguyen2023improving}. The importance of data quality and filtering has also been highlighted by {\small DataComp}~\citep{gadre2024datacomp}, which explicitly fixes the model and training procedure and instead makes dataset construction the central challenge, with participants selecting and curating image-text pairs from large-scale web data. While these approaches can improve the quality of cross-modal supervision, they treat misalignment primarily as a property of the data to be corrected or removed. This can be restrictive in applied domains, such as medical imaging or Earth observation, where large-scale, high-quality paired data are difficult to obtain, and where different modalities may naturally contain complementary information. This raises a broader question: rather than enforcing stronger alignment between modalities, can multimodal models learn to exploit their interactions and complementary information directly?
}

{\noindent
\textbf{Multimodal learning.} Rather than relying solely on cross-modal alignment, recent multimodal learning approaches explicitly model interactions between modalities. {\small FactorCL}~\citep{liang2023factorized}, for example, separates shared and modality-specific information, while {\small CoMM}~\citep{dufumier2024align} was specifically designed to learn shared, unique, and synergistic information between modalities. {\small CoMM} has shown promising results on multimodal tasks, including vision and language, but how such multimodal representations translate to capabilities traditionally associated with VLMs, such as image-only understanding, zero-shot classification, and image-text retrieval, remains less explored. In this work, we investigate this question through large-scale experiments, studying how multimodal representations behave under varying degrees of image-text alignment, and how explicit alignment can be incorporated without compromising their multimodal capabilities.
}

\section{VLM robustness to data misalignment}
\label{sec:vlm_analysis}
In this section, we study how the degree of image-text alignment in the pretraining data affects the multimodal representations learned by VLMs. To do so in a controlled setting, we first compute an alignment score for each image-text pair and use predefined thresholds on this score to partition the pretraining dataset into splits of increasing alignment (Sec.~\ref{sec:misalignment_protocol}). We then train VLMs on each split and evaluate them on a range of visual and multimodal downstream tasks.
\subsection{Background}
\label{sec:background}

\paragraph{Notation.} Let $E_I$ and $E_T$ be Transformer-based image and text encoders. An image-text pair $x=(x_I, x_T)$ is mapped to unimodal latent representations $(z_I, z_T)=(E_I(x_I), E_T(x_T))$. $\mathcal{L}_{\text{NCE}}$ stands for the InfoNCE loss~\citep{oord2018representation}.

\vspace{0.5em}
\noindent\textbf{CLIP: aligning the two modalities.} {\small CLIP}~\citep{radford2021learning} directly aligns the image and text representations with a symmetric InfoNCE objective:
\begin{equation}
    \mathcal{L}_{\text{CLIP}}(z_I, z_T) = \frac{1}{2}\left(\mathcal{L}_{\text{NCE}}(z_I, z_T)+\mathcal{L}_{\text{NCE}}(z_T, z_I)\right).
\end{equation}
Because the only training signal is the \emph{agreement} between an image and its caption, {\small CLIP} is encouraged to retain information that both modalities share, and has no incentive to encode what only one modality conveys.

\vspace{0.5em}
\noindent\textbf{CoMM: aligning multimodal views.} Cross-modal objectives such as {\small CLIP} implicitly rely on the \emph{multiview redundancy} assumption, i.e., that the task-relevant information is shared between modalities. However, this information is often distributed across modalities in other ways. Given a downstream task $y$, partial information decomposition (PID)~\citep{williams2010nonnegative, bertschinger2014quantifying} decomposes the information that the two modalities carry about $y$ into four terms, $I(x_I, x_T; y) = R + U_I + U_T + S$. \emph{Redundancy} $R$ is the information about $y$ available from either modality; \emph{uniqueness} $U_i$ is the information available only from modality $i$; and \emph{synergy} $S$ is the information that becomes available only when both modalities are observed together. Under multiview redundancy, cross-modal contrastive methods can only learn $R$~\citep{dufumier2024align}.

{\small CoMM}~\citep{dufumier2024align} overcomes this limitation by aligning multimodal rather than unimodal representations. A fusion Transformer $f$ maps the unimodal representations to a single multimodal representation $z=f(z_I, z_T)$. Two label-preserving multimodal augmentations of $x$ yield the views $z'=f(z_I', z_T')$ and $z''=f(z_I'', z_T'')$, and masking all modalities but one yields the masked-modality views $z_I^M=f(z_I', \varnothing)$ and $z_T^M=f(\varnothing, z_T')$. {\small CoMM} then maximizes the mutual information between these views:
\begin{equation}
    \label{eq:comm}
    \mathcal{L}_{\text{CoMM}} = \underbrace{\mathcal{L}_{\text{NCE}}(z', z'')}_{\text{multimodal invariance}} + \sum_{i\in\{I,T\}} \underbrace{\frac{1}{2}\left(\mathcal{L}_{\text{NCE}}(z_i^M, z')+\mathcal{L}_{\text{NCE}}(z_i^M, z'')\right)}_{\text{unimodal information preservation}}.
\end{equation}
Minimizing the first term captures all interactions $R + S + U_I + U_T$, provided the augmentations preserve task-relevant information, while each unimodal term captures the information $R + U_i$ contained in modality $i$. In practice, both terms are complementary: the unimodal terms accelerate the learning of modality-specific features, which the first term then combines to capture synergy.

Interestingly, {\small CoMM} never compares $z_I^M$ and $z_T^M$ directly, and thus has no explicit cross-modal alignment term. Redundancy is nonetheless learned, as it appears in every term of~\eqref{eq:comm}.

\vspace{2em}
\subsection{Misalignment protocol}
\label{sec:misalignment_protocol}

\begin{wrapfigure}{r}{0.5\textwidth}
    \vspace{-4.5em}
    \centering
\input{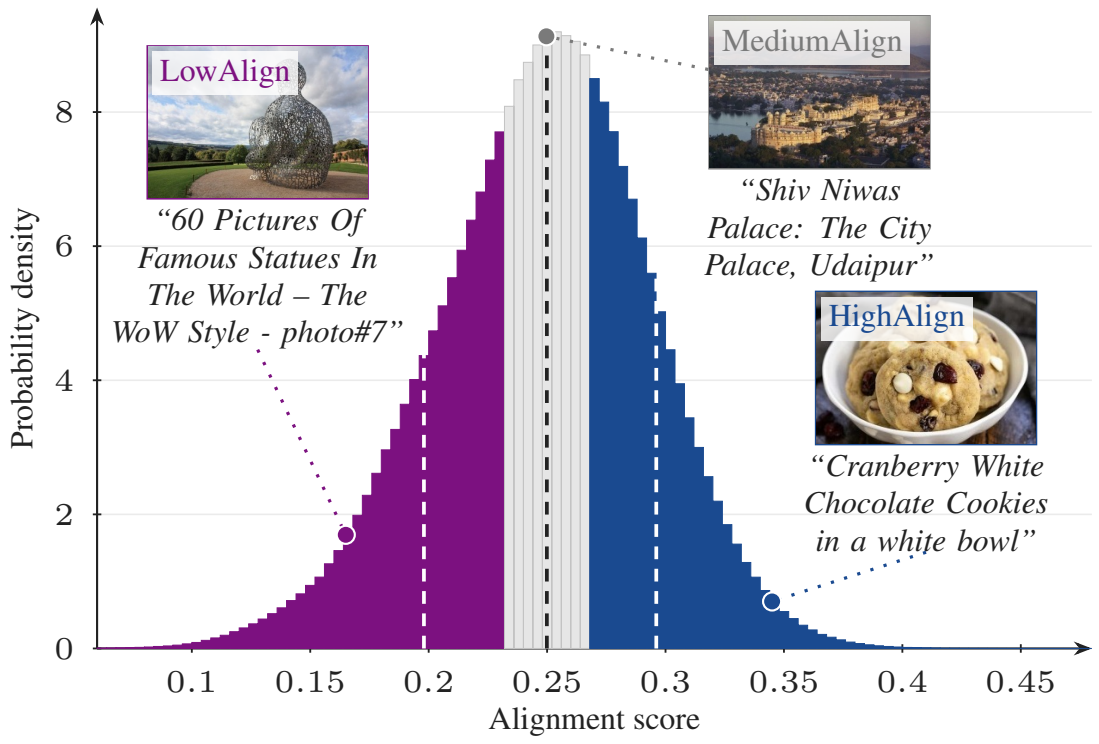}
    \vspace{-2em}
    \caption{\textbf{CC12M alignment-score distribution and its three splits.} \small{PE-Core-G14 image-text
    alignment score over {\small CC12M} pairs; the splits are tertiles of it, with means $\mu = 0.20$ / $0.25$ /
    $0.30$ (dashed).}}
\label{fig:cc12m_alignment_distribution}
\vspace{-2.0em}
\end{wrapfigure}

To study the effect of data misalignment on the performance of VLMs, we create three splits of {\small CC12M} with controlled levels of image-text alignment. We define an alignment score between the image and text representations coming from a Perception Encoder G14~\citep{bolya2026perception} by measuring their cosine similarity\rebuttal{, which we use as a proxy for the quality of the image-text correspondence}. We define a \textbf{LowAlign}, \textbf{MediumAlign} and \textbf{HighAlign} split by selecting 3 million image-text pairs in each portion of the distribution, see Fig.~\ref{fig:cc12m_alignment_distribution}. 
All splits contain the same number of training pairs, so the comparison is not confounded by the amount of pretraining data, and the rest of the training setup is held fixed across splits. \rebuttal{Differences in downstream performance therefore cannot come from the data scale or the training budget. Since a similarity score may also vary with other properties of the data, we report statistics of the three splits in~\autoref{sec:appendix:split_stats} and complement them with a controlled experiment in which only the pairing of images and captions changes (\autoref{sec:appendix:control_exp_misalign}).} This lets us compare directly how different multimodal objectives respond to increasingly well-aligned supervision.

\subsection{CoMM is robust to data misalignment for multimodal and visual tasks}

We evaluate the multimodal representations of state-of-the-art VLMs, including {\small CLIP}~\citep{radford2021learning}, {\small SLIP}~\citep{mu2022slip}, {\small TIPS}~\citep{maninis2025tips}, and {\small CoMM}~\citep{dufumier2024align}, across five multimodal tasks (see Section~\ref{sec:evaluation_suite} for more details) when pretrained on the three splits of {\small CC12M}. We also evaluate their visual representations on ImageNet using linear probing to evaluate the capacity of VLMs to extract unique information from a single modality (images, in this case).

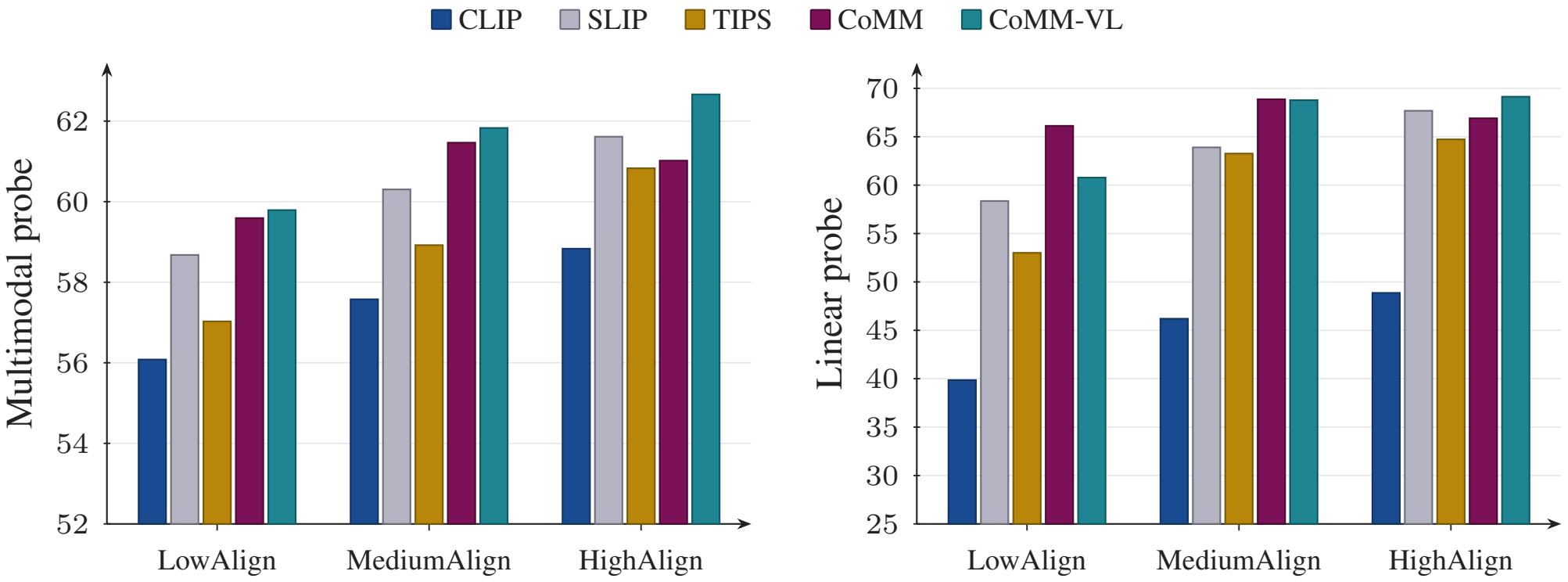
\begin{figure}[t]
    \centering
    \definecolor{f3clip}{HTML}{1A4A90}\definecolor{f3clipe}{HTML}{123566}
\definecolor{f3slip}{HTML}{B4B4C2}\definecolor{f3slipe}{HTML}{6F6F7E}
\definecolor{f3tips}{HTML}{B8860B}\definecolor{f3tipse}{HTML}{7A5A07}
\definecolor{f3comm}{HTML}{7C1158}\definecolor{f3comme}{HTML}{4C0A35}
\definecolor{f3commvl}{HTML}{208592}\definecolor{f3commvle}{HTML}{0F5A63}
\definecolor{f3ink}{HTML}{222222}

\pgfplotsset{
    f3axis/.style={
        scale only axis, axis lines=left, clip=false,
        axis line style={-{Stealth[length=3.4pt, width=2.6pt]}, f3ink, line width=0.4pt},
        tick style={f3ink, line width=0.35pt}, major tick length=1.6pt,
        tick label style={font=\scriptsize, text=f3ink},
        label style={font=\scriptsize, text=f3ink},
        ymajorgrids, major grid style={black!10, line width=0.3pt},
    },
}

\begin{tikzpicture}
\begin{axis}[f3axis, name=p0,
    width=5.45cm, height=3.90cm,
    ybar, bar width=6.6pt,
    ymin=52.00, ymax=63.45,
    ytick={52,54,56,58,60,62},
    symbolic x coords={g0, g1, g2}, xtick=data,
    xticklabels={LowAlign, MediumAlign, HighAlign},
    x tick label style={font=\scriptsize, yshift=-1pt},
    ylabel={Multimodal probe}, ylabel style={font=\small, yshift=-3pt},
    enlarge x limits=0.26]
    \addplot[fill=f3clip, draw=f3clipe, line width=0.4pt, bar shift=-15.60pt] coordinates {(g0,56.081) (g1,57.576) (g2,58.832)};
    \addplot[fill=f3slip, draw=f3slipe, line width=0.4pt, bar shift=-7.80pt] coordinates {(g0,58.677) (g1,60.304) (g2,61.613)};
    \addplot[fill=f3tips, draw=f3tipse, line width=0.4pt, bar shift=0.00pt] coordinates {(g0,57.027) (g1,58.920) (g2,60.829)};
    \addplot[fill=f3comm, draw=f3comme, line width=0.4pt, bar shift=7.80pt] coordinates {(g0,59.592) (g1,61.464) (g2,61.018)};
    \addplot[fill=f3commvl, draw=f3commvle, line width=0.4pt, bar shift=15.60pt] coordinates {(g0,59.790) (g1,61.829) (g2,62.662)};
\end{axis}

\begin{axis}[f3axis, name=p1,
    width=5.45cm, height=3.90cm,
    at={(p0.south east)}, anchor=south west, xshift=1.40cm,
    ybar, bar width=6.6pt,
    ymin=25.00, ymax=72.65,
    ytick={25,30,35,40,45,50,55,60,65,70},
    symbolic x coords={g0, g1, g2}, xtick=data,
    xticklabels={LowAlign, MediumAlign, HighAlign},
    x tick label style={font=\scriptsize, yshift=-1pt},
    ylabel={Linear probe}, ylabel style={font=\small, yshift=-3pt},
    enlarge x limits=0.26]
    \addplot[fill=f3clip, draw=f3clipe, line width=0.4pt, bar shift=-15.60pt] coordinates {(g0,39.856) (g1,46.198) (g2,48.864)};
    \addplot[fill=f3slip, draw=f3slipe, line width=0.4pt, bar shift=-7.80pt] coordinates {(g0,58.360) (g1,63.898) (g2,67.682)};
    \addplot[fill=f3tips, draw=f3tipse, line width=0.4pt, bar shift=0.00pt] coordinates {(g0,53.004) (g1,63.260) (g2,64.724)};
    \addplot[fill=f3comm, draw=f3comme, line width=0.4pt, bar shift=7.80pt] coordinates {(g0,66.122) (g1,68.870) (g2,66.904)};
    \addplot[fill=f3commvl, draw=f3commvle, line width=0.4pt, bar shift=15.60pt] coordinates {(g0,60.780) (g1,68.780) (g2,69.134)};
\end{axis}

\node[anchor=south, font=\scriptsize, text=f3ink, inner sep=0pt, yshift=7.5pt] at (current bounding box.north)
    {\tikz[baseline={2.30pt-0.74ex}]{\draw[fill=f3clip, draw=f3clipe, line width=0.4pt, rounded corners=0.2pt] (0,0) rectangle (4.6pt,4.6pt);}~CLIP\hspace{9pt}\tikz[baseline={2.30pt-0.74ex}]{\draw[fill=f3slip, draw=f3slipe, line width=0.4pt, rounded corners=0.2pt] (0,0) rectangle (4.6pt,4.6pt);}~SLIP\hspace{9pt}\tikz[baseline={2.30pt-0.74ex}]{\draw[fill=f3tips, draw=f3tipse, line width=0.4pt, rounded corners=0.2pt] (0,0) rectangle (4.6pt,4.6pt);}~TIPS\hspace{9pt}\tikz[baseline={2.30pt-0.74ex}]{\draw[fill=f3comm, draw=f3comme, line width=0.4pt, rounded corners=0.2pt] (0,0) rectangle (4.6pt,4.6pt);}~CoMM\hspace{9pt}\tikz[baseline={2.30pt-0.74ex}]{\draw[fill=f3commvl, draw=f3commvle, line width=0.4pt, rounded corners=0.2pt] (0,0) rectangle (4.6pt,4.6pt);}~CoMM-VL};
\end{tikzpicture}
    \vspace{-0.5em}
    \caption{\textbf{Multimodal and visual representations across the {\small CC12M} alignment splits.} \rebuttal{All models are pre-trained for 50k steps on each split. CoMM is robust to data misalignment on both multimodal and unimodal visual tasks, outperforming all previous VLMs on the LowAlign and MediumAlign split by a large margin. {\small\method{}}, introduced in Sec.~\ref{sec:method}, also outperforms all previous VLMs on these two splits.}}
    \label{fig:mm_cc12m_splits}
\end{figure}

Looking at Fig.~\ref{fig:mm_cc12m_splits}, we show that {\small CLIP} is the most sensitive model to data misalignment, under-performing compared to {\small CoMM} on the low-align split by $-26$\% linear probing accuracy on ImageNet and $-3.5$\% on multimodal tasks. More recent approaches such as {\small TIPS} or {\small SLIP} highly improve the visual and multimodal representations over {\small CLIP} but still lag behind {\small CoMM} on the low-align split ($-8$\% accuracy on ImageNet and $-1$\% on multimodal tasks for {\small SLIP}). This result holds also across the medium-align split, suggesting that learning only redundant information across modalities is suboptimal when data are misaligned and learning unique, synergistic and redundant information across modalities is key for strong multimodal learning~\citep{dufumier2024align}. On the high-align split, {\small CoMM} still outperforms the recent {\small TIPS} approach while being slightly worse than {\small SLIP} in this case ($-0.8$\% accuracy on ImageNet and $-0.6$\% on multimodal tasks). In this case, the result is somehow less surprising, since mostly redundant information is present across modalities, favoring alignment-based models.

\rebuttal{The controlled experiment of~\autoref{sec:appendix:control_exp_misalign}, in which we shuffle a fixed proportion of the captions of the HighAlign split, leads to the same conclusions as the splits, which supports attributing these differences to the image-text correspondence.}

\subsection{CoMM's limitations on cross-modal tasks}

While {\small CoMM} produces strong multimodal and visual representations, it is not clear how to perform cross-modal tasks such as zero-shot classification or image-text retrieval from the original architecture~\citep{dufumier2024align}. The natural approach is to compare the ``fused" representations $(z_I^M, z_T^M)$, which are obtained by passing each modality through the fusion module with the other one masked. Another approach would be to compare the ``native" representations $(z_I, z_T)$ (before fusion) but the two unimodal spaces are not comparable in {\small CoMM}'s original architecture (different dimensionalities and no projections). We thus keep the first approach.

\begin{wraptable}{r}{0.45\linewidth}
    \vspace{-1em}
    \centering
    \caption{\small{\textbf{Zero-shot and retrieval results on {\small CC12M} and {\small LAION-COCO}.} \rebuttal{CoMM under-performs on cross-modal tasks compared to alignment-based VLMs.}}
    }
    \vspace{-0.5em}\label{tab:cc12m_laion_cross_modal_task_comm}
    \setlength{\tabcolsep}{6pt}
    \resizebox{\linewidth}{!}{
    \begin{NiceTabular}{lcccccc}
        \toprule
        \multirow{2}{*}{Method} & \multicolumn{3}{c}{CC12M} & \multicolumn{3}{c}{LAION-COCO} \\
        \cmidrule(lr){2-4}\cmidrule(lr){5-7}
         & {\small ZS} & {\small i2t} & {\small t2i} & {\small ZS} & {\small i2t} & {\small t2i} \\
        \midrule
        CLIP               & \textbf{39.3} & \rebuttal{\textbf{45.0}} & \rebuttal{\textbf{39.5}} & 57.1 & \rebuttal{69.6} & \rebuttal{59.7} \\
        SigLIP             & 25.8 & \rebuttal{33.1} & \rebuttal{27.1} & \textbf{57.7} & \rebuttal{\textbf{70.5}} & \rebuttal{\textbf{60.8}} \\
        \midrule
        CoMM               & 33.6 & \rebuttal{35.3} & \rebuttal{32.2} & 40.2 & \rebuttal{46.5} & \rebuttal{37.4} \\
        \bottomrule
    \end{NiceTabular}
    }
    \vspace{-1em}
\end{wraptable}

We report the performance in Table~\ref{tab:cc12m_laion_cross_modal_task_comm} on {\small CC12M} (full split) and at large-scale on {\small LAION-COCO} (402M pairs, see Sec.~\ref{sec:exp_setup}), using {\small CLIP} and {\small SigLIP} models as baselines\footnote{In order to avoid early over-fit of {\small CLIP} on {\small CC12M}, we use strong SimCLR image augmentations.}. We observe that {\small CoMM} performs poorly while having very good unimodal (visual) representations: $73.9$\% and $73.7$\% linear probe accuracy on ImageNet on {\small CC12M} and {\small LAION-COCO} respectively. We hypothesize that the visual and language space are rich but not aligned enough to perform these tasks, leading us to ask: can we combine the best of both multimodal and cross-modal worlds?

\section{\method{}: aligning modalities in the multimodal space}
\label{sec:method}

\begin{figure}[tpb!]
    \centering
    \includegraphics[width=0.99\linewidth]{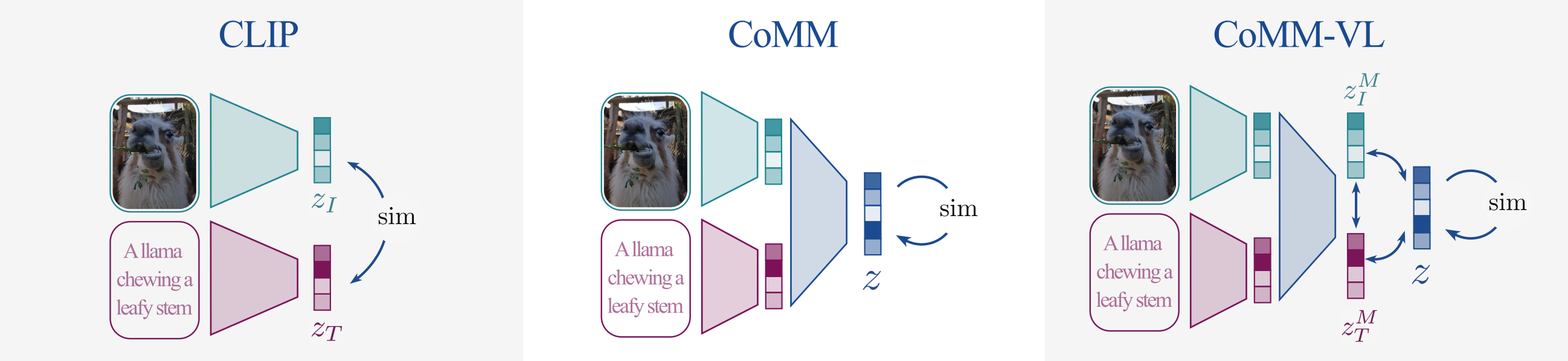}
    \caption{\textbf{Overview of the {\small\method{}} architecture.} Compared to {\small CoMM}, \rebuttal{{\small CoMM-VL} preserves all its loss terms and} adds a cross-modal alignment objective in the fused space, which allows the model to produce consistent visual and textual representations for downstream zero-shot transfer and image-text retrieval tasks while keeping its strong multimodal capacity.}
    \label{fig:commv2}
\end{figure}

As shown in the previous section, {\small CoMM} learns strong multimodal representations when pretrained on vision-language data. However, it never aligns the image and text representations with each other (see Section~\ref{sec:background}). As a result, it underperforms on tasks that require comparing an image and a text directly, such as cross-modal retrieval or zero-shot classification. In this section, we introduce {\small\method{}}, which extends {\small CoMM} with an explicit cross-modal alignment in the multimodal space, so that a single model provides both multimodal representations and aligned unimodal representations. Fig.~\ref{fig:commv2} gives an overview of our approach, compared to {\small CoMM} and {\small CLIP}.

\paragraph{Architecture and training.} {\small\method{}} follows {\small CoMM}'s architecture. The image and text encoders $E_I$ and $E_T$ map an image-text pair $x=(x_I, x_T)$ to sequences of token embeddings $(z_I, z_T)$. These are processed by a fusion Transformer $f$, which outputs the multimodal representation $z=f(z_I, z_T)$.

During training, two augmentations $t'$ and $t''$ are drawn and applied to each image-text pair $x$, obtaining $x'=t'(x)$ and $x''=t''(x)$. Each augmentation combines SimCLR image transformations~\citep{chen2020simple} with random text masking. We also consider the masked-modality inputs $(x_I', \varnothing)$ and $(\varnothing, x_T')$, where only one modality is kept. These four inputs are encoded by the network to obtain four embeddings, namely $z'$, $z''$, $z_I^M$ and $z_T^M$.

\paragraph{Loss function.}  {\small CoMM}'s objective aligns the multimodal views $z'$ and $z''$ with each other and each masked-modality view $z_i^M$ with both multimodal views (see~\eqref{eq:comm}), but it never aligns image and text representations with each other. We propose to additionally align the masked-modality representations $(z_I^M, z_T^M)$ in the multimodal space consistently with {\small CoMM}'s objective. Of note, the additional computational cost is negligible, since these representations are already computed during {\small CoMM}'s training. We thus propose an additional symmetric InfoNCE loss between representations:
\begin{equation}
    \mathcal{L}_{\text{CoMM-VL}} = \mathcal{L}_{\text{CoMM}} + \mathcal{L}_{\text{CLIP}}(z_I^M, z_T^M) 
\end{equation}

\paragraph{Inference.} At inference, no augmentations are applied, and {\small\method{}} can be used in two ways depending on the task. For multimodal tasks, the image-text pair $x=(x_I, x_T)$ is processed through the full network to obtain the multimodal representation $z=f(z_I, z_T)$, which can be transferred by linear probing or by fine-tuning the whole architecture, as in {\small CoMM}. For cross-modal tasks, images and texts are instead embedded separately through the masked-modality paths, yielding $z_I^M=f(z_I, \varnothing)$ and $z_T^M=f(\varnothing, z_T)$, and compared with cosine similarity.

\vspace{0.5em}

\section{Experiments}

\subsection{Setup}
\label{sec:exp_setup}
We evaluate {\small\method{}} when pretrained at different data scales and we compare it against the previous VLMs. We pretrain at two scales: first on {\small CC12M} (full split) for 50k steps and we evaluate the representation on our complete evaluation suite (see Sec.~\ref{sec:evaluation_suite}). Second, we perform pretraining for 100k steps at a larger scale on {\small LAION-COCO}~\citep{schuhmann2022laioncoco} containing 402M images from {\small LAION-5B}~\citep{schuhmann2022laion} captioned \rebuttal{with the original web alt-text}. All models are pretrained from scratch with the same batch size $16{,}384$, a ViT-B/16~\citep{dosovitskiy2020image} as vision encoder and a 12-layer Transformer~\citep{radford2021learning} as text encoder (see Supplementary~\ref{sec:implementation_details} for more details).

\paragraph{Implementation details.} For the fusion encoder, \rebuttal{{\small CoMM} keeps the single Transformer layer of its original recipe~\citep{dufumier2024align}, while {\small\method{}} uses two layers: the second layer brings it a small additional gain on retrieval and at large scale, whereas it does not improve the linear and multimodal probes of {\small CoMM} (Table~\ref{tab:ablation} and~\autoref{sec:appendix:ablation_architecture}).} We use token pooling before fusion for small-to-medium scale pretraining data (full {\small CC12M} and its subparts). For larger-scale experiments, we do not use any pooling and we encode all visual and textual tokens along with their CLS tokens. In this case, we use attention normalization to stabilize the training. We use SimCLR's image augmentation~\citep{chen2020simple} for training {\small CoMM} and {\small\method{}} and we use random text masking with probability $p=0.15$ for all experiments except on {\small LAION-COCO} for {\small\method{}} where we set $p=0$ (no masking)\rebuttal{, as we found it to work best in our ablations (see \autoref{tab:ablation_loss_tokens} in \autoref{sec:appendix:ablation_architecture})}. 

\vspace{0.5em}
\subsection{Evaluation suite}
\label{sec:evaluation_suite}
\vspace{0.5em}

\paragraph{Multimodal tasks.} To assess VLM representations, we consider diverse multimodal downstream tasks requiring reasoning across modalities, with a focus on datasets exhibiting strong cross-modal synergy~\citep{liang2024hemm}. We evaluate on MM-IMDb~\citep{mmimdb} for multi-label movie genre classification from posters and plot summaries; Hateful Memes~\citep{kiela2020hateful} for hateful content detection from memes combining images and overlaid text; SNLI-VE~\citep{snli-ve} for visual natural language inference, where an image and hypothesis must be classified as entailment, contradiction, or neutrality; VQAv2~\citep{vqa2.0} for visual question answering requiring reasoning about objects, attributes, and relationships in images; and Fashion-Gen~\citep{rostamzadeh2018fashion} for product-category prediction from clothing images and their textual descriptions. In what follows, we denote MM the linear probe performance average over these five tasks; the per-task results are given in \autoref{tab:appendix_mm_per_dataset}.

\paragraph{Vision-Language alignment tasks.} We further evaluate the cross-modal capacities of VLMs through zero-shot accuracy (ZS) on ImageNet (how well a textual concept is aligned with its visual representation?), denoted ZS, and through image-to-text and text-to-image retrieval tasks averaged on Flickr30k~\citep{flickr30k}, MS-COCO~\citep{coco}, \rebuttal{DOCCI~\citep{onoe2024docci}, and ImageInWords (IIW)~\citep{garg2024imageinwords}} denoted i2t and t2i. The per-dataset retrieval results are given in \autoref{tab:appendix_retrieval_per_dataset}. 

\paragraph{Visual tasks: in-domain, robustness and fine-grained zero-shot transfer.} We evaluate the visual representation using linear probing on ImageNet (LP). Zero-shot accuracy on ImageNet measures transfer to a distribution close to the web images the models are pre-trained on. Two further zero-shot suites probe transfer away from it. The first is three ImageNet robustness variants: ImageNet-R~\citep{hendrycks2021many} (artistic renditions), ImageNet-Sketch~\citep{wang2019learning} (hand drawings) and ImageNetV2~\citep{recht2019imagenet} (an independent re-collection of the original test set). All three live in ImageNet's label space, so they reuse its class names and its prompt ensemble, and each is scored over the subset of classes it covers; the tables report the average over the three, denoted IN-var. The second is nine fine-grained classification datasets: Caltech101, Oxford Pets, Cars~\citep{cars}, Flowers 102, Food-101, FGVC-Aircraft, SUN397~\citep{sun}, DTD~\citep{dtd} and UCF101, using the same test splits as~\cite{coop} and a single handcrafted prompt per dataset, which makes the per-dataset numbers comparable with published ones; this is therefore a different measurement from the linear probes above, even for a dataset that appears in both suites. The tables report the average over the nine, denoted FG, and the per-dataset numbers are given in \autoref{sec:appendix:zs_detail}.

\begin{table*}[t]
    \providecolor{dataset_gray}{gray}{0.93}
    \providecolor{ours_blue}{RGB}{232,240,254}
    \providecommand{\oursrow}{\rowcolor{ours_blue}}
    \centering
    \caption{\textbf{\method{} results when pre-training on {\small CC12M} and {\small LAION-COCO}.}
    All models use the same ViT-B/16 architecture. \rebuttal{CoMM-VL benefits from CoMM's strong multimodal capacities while also showing improved cross-modal performance, outperforming previous VLMs at medium scale. At large scale, CoMM-VL matches TIPS on cross-modal tasks and is ahead of it on visual and multimodal tasks. $^{\ast}$: linear probe taken at the output of the fusion module (512-d); every other row uses the backbone's CLS token (768-d), see \autoref{sec:appendix:ablation_readout}.}
    }
    \vspace{-0.5em}
    \label{tab:pretrain_cc12m_laion_coco}
    \setlength{\tabcolsep}{12pt}
    \resizebox{0.9\linewidth}{!}{
    \begin{NiceTabular}{@{\hspace{4pt}}c@{\hspace{5pt}} lccccc>{\color{rebuttal_color}}c>{\color{rebuttal_color}}c}
        \toprule
        & \multirow{3.2}{*}{\quad \textbf{Method}} & \multicolumn{3}{c}{Zero-shot} & \multicolumn{1}{c}{Linear probe} & \multicolumn{1}{c}{MM-LP} & \multicolumn{2}{c}{\color{rebuttal_color}Retrieval} \\
        \cmidrule(lr){3-5}
        \cmidrule(lr){6-6}
        \cmidrule(lr){7-7}
        \cmidrule(lr){8-9}
        & & {\small IN-1k} & {\small IN-var} & {\small FG} & {\small top-1} & {\small avg} & {\small i2t} & {\small t2i} \\
        \midrule
        \Block[fill=dataset_gray]{7-1}
        {\rotatebox[origin=c]{90}{\small \emph{CC12M}}}
        & CLIP & 27.2 & 25.4 & 25.9 & 58.2 & 60.1 & 36.7 & 30.5 \\
        & CLIP$^\dagger$ & \underline{39.3} & \underline{37.0} & 31.8 & 68.9 & 61.4 & 45.0 & 39.5 \\
        & SigLIP & 25.8 & 23.4 & 23.0 & 57.0 & 59.4 & 33.1 & 27.1 \\
        & SLIP & 34.6 & 31.1 & 29.5 & 66.2 & 61.5 & 47.6 & 40.8 \\
        & TIPS & 37.7 & 35.8 & \underline{32.2} & 70.7 & 61.2 & \underline{51.2} & \underline{44.5} \\
        & CoMM & 33.6 & 29.4 & 31.9 & \underline{73.9} & \textbf{64.4} & 35.3 & 32.2 \\
        \oursrow
        & \method{} & \rebuttal{\textbf{41.5}} & \rebuttal{\textbf{40.7}} & \rebuttal{\textbf{36.9}} & \rebuttal{\textbf{74.2}} & \rebuttal{\underline{63.7}} & \rebuttal{\textbf{54.1}} & \rebuttal{\textbf{46.9}} \\
        \midrule
        \Block[fill=dataset_gray]{6-1}
        {\rotatebox[origin=c]{90}{\small \emph{LAION-COCO}}}
        & CLIP & 57.1 & 54.0 & 61.6 & 75.0 & 66.5 & 69.6 & 59.7 \\
        & SigLIP & 57.7 & 55.2 & 61.4 & 72.6 & 66.6 & 70.5 & 60.8 \\
        & SLIP & 56.5 & 51.9 & 60.8 & \underline{75.3} & 66.5 & 69.5 & 60.0 \\
        & TIPS & \underline{58.8} & \underline{56.4} & 61.9 & 75.0 & 66.4 & \textbf{71.3} & \underline{61.8} \\
        & CoMM & 40.2 & 36.9 & 45.9 & 73.7 & \textbf{67.2} & 46.5 & 37.4 \\
        \oursrow
        & \method{} & \textbf{59.0} & \textbf{58.1} & \textbf{62.3} & \textbf{75.7}\rebuttal{$^{\ast}$} & \underline{67.0} & \underline{71.2} & \textbf{62.0} \\
        \bottomrule
    \end{NiceTabular}
    }
\end{table*}

\vspace{0.5em}
\subsection{Main results at medium scale}
\label{sec:exp:main}

We present the results on {\small CC12M} in Table~\ref{tab:pretrain_cc12m_laion_coco}. {\small\method{}} is the clear headline: it tops every alignment-sensitive metric while also posting the best linear probe and \rebuttal{staying close to {\small CoMM}'s MM-LP}, confirming that adding a cross-modal alignment objective to {\small CoMM} closes its original weakness without sacrificing its multimodal strength. Plain {\small CoMM} tells the flip side of that story: best on concat MM-LP and a close second on ImageNet linear probe, but well behind on retrieval (\rebuttal{35.3/32.2} vs. {\small\method{}}'s \rebuttal{54.1/46.9}) and zero-shot (33.6 vs. \rebuttal{41.5}), the exact gap {\small\method{}} was built to fix. Among the alignment-only baselines, strong augmentation is doing a lot of the work for {\small CLIP}: +12.1 ZS (27.2→39.3) and +10.7 LP (58.2→68.9) over vanilla {\small CLIP}, but only +1.3 on MM-LP (60.1→61.4), suggesting it mainly improves representation quality rather than cross-modal complementarity.

\rebuttal{We further evaluate {\small\method{}} on the alignment splits to verify its robustness to misaligned data (Table~\ref{tab:splits_commvl}). The alignment loss does not reintroduce {\small CLIP}'s sensitivity to misalignment. On LowAlign, {\small\method{}} matches {\small CoMM} on the multimodal probe (59.8 vs. 59.6) and in zero-shot accuracy (17.4 vs. 18.3), and improves retrieval, while {\small CLIP} is far below on all three. On MediumAlign and HighAlign, it matches or outperforms {\small CoMM} on every metric. On the linear probe on LowAlign, {\small\method{}} retains most of {\small CoMM}'s advantage: it stays 20.9 points above {\small CLIP}, 5.3 points below {\small CoMM}. The controlled experiment in which 50\% of the captions of the HighAlign split are shuffled shows a similar trend: {\small CoMM} and {\small\method{}} remain well above {\small CLIP} on the visual and multimodal probes, and {\small\method{}} is the most robust of the three on cross-modal tasks (see \autoref{sec:appendix:control_exp_misalign}).}

\vspace{1em}

\subsection{Does it hold at scale? }
\label{sec:exp:scale}

On {\small LAION-COCO} at larger scale, {\small\method{}} is essentially on par with {\small CoMM} on multimodal tasks (67.0 vs. 67.2 MM-LP) while decisively closing the gap everywhere else: it \rebuttal{matches {\small TIPS} on cross-modal tasks, slightly ahead in} zero-shot IN-1k \rebuttal{(59.0 vs. 58.8) and on par in} retrieval (\rebuttal{71.2 i2t, 62.0 t2i vs. 71.3/61.8})\rebuttal{, and leads on visual tasks, with the best} IN-var (58.1)\rebuttal{,} FG (62.3) \rebuttal{and} LP (75.7) among all methods — all without any teacher-student distillation, unlike {\small TIPS}. This is a sharp reversal from {\small CoMM} alone, which collapses on cross-modal tasks when tokens are pooled before fusion (\rebuttal{46.5 i2t, 37.4 t2i}, IN-1k 40.2): at this scale, keeping visual and textual tokens unpooled before fusion becomes clearly beneficial, a scaling trend we did not observe on the smaller {\small CC12M} splits. Notably, {\small\method{}}'s fusion space is only 512-d, \rebuttal{against at least 1024-d for the concatenated representation of the baselines}, yet it still yields the strongest or near-strongest multimodal probe accuracy in the table — evidence that at scale the fusion encoder learns to non-linearly aggregate multimodal information rather than relying on the raw dimensionality of a concatenated representation.

\subsection{Frozen-LLM bridge evaluation.}

\begin{wraptable}{r}{0.6\textwidth}
    \providecolor{ours_blue}{RGB}{232,240,254}
    \providecommand{\oursrow}{\rowcolor{ours_blue}}
    \vspace*{-1.2em}
    \centering
        \caption{\textbf{POPE object hallucination under a frozen LLM.} \rebuttal{CoMM-VL representation can be transferred to multimodal LLMs, better than state-of-the-art VLMs.}}
        \vspace{-0.5em}
    \begin{minipage}{.9\linewidth}
        \centering
        \label{tab:llm_bridge_pope}
        \setlength{\tabcolsep}{4pt}
        \resizebox{\linewidth}{!}{%
        \begin{NiceTabular}{lcccccc}
            \toprule
            \multirow{2}{*}{Method} & \multicolumn{3}{c}{Llama-3.2-1B} & \multicolumn{3}{c}{Qwen2-1.5B} \\
            \cmidrule(lr){2-4}\cmidrule(lr){5-7}
             & {\small Acc} & {\small F1} & {\small Yes-ratio} & {\small Acc} & {\small F1} & {\small Yes-ratio} \\
            \midrule
            Random  & 49.8 & 61.8 & 81.2 & 53.6 & 63.8 & 78.3 \\
            CLIP    & 62.8 & 64.7 & 55.3 & 79.0 & 78.0 & 45.2 \\
            SigLIP  & 76.6 & \underline{74.7} & 42.6 & 79.0 & 77.6 & 44.1 \\
            CoMM    & \textbf{77.3} & 74.6 & 39.5 & \underline{79.7} & \underline{78.3} & 43.3 \\
            \oursrow
            CoMM-VL & \underline{77.2} & \textbf{75.4} & 43.0 & \textbf{80.8} & \textbf{79.3} & 42.8 \\
            \bottomrule
        \end{NiceTabular}%
        }
    \end{minipage}
    \vspace{-1em}
\end{wraptable}

A key downstream role of vision-language encoders is to serve as frozen visual front-ends for multimodal LLMs, where their patch tokens are mapped into the language model embedding space through a lightweight projector. We therefore evaluate whether the representations learned by {\small CoMM} and {\small\method{}} transfer to this setting. We freeze both the visual encoder and the LLM, train only the projector on VQAv2, and evaluate object hallucination on POPE. As shown in \autoref{tab:llm_bridge_pope}, {\small CoMM} and {\small\method{}} consistently outperform the {\small CLIP} and {\small SigLIP} baselines across both Llama-3.2-1B and Qwen2-1.5B. The gains are particularly pronounced with Llama, where {\small\method{}} improves over {\small CLIP} by 14.4 points in accuracy and 10.7 points in F1, while matching {\small CoMM} in accuracy and achieving the highest F1. With Qwen, despite substantially stronger {\small CLIP} and {\small SigLIP} baselines, {\small\method{}} further improves over {\small CoMM} by roughly one point in both accuracy and F1, reaching 80.8 and 79.3, respectively. Overall, these results show that the gains of {\small\method{}} extend beyond standalone vision-language evaluation and transfer to multimodal LLMs through a lightweight learned bridge.

\subsection{Ablation study}
\label{sec:exp:ablation_study}

\begin{wraptable}{r}{0.65\textwidth}
    \providecolor{ours_blue}{RGB}{232,240,254}
    \providecommand{\oursrow}{\rowcolor{ours_blue}}
    \vspace{-1em}
    \begin{minipage}{\linewidth}
        \centering
        \caption{\textbf{Effect of cross-modal alignment and fusion depth on CC12M.} We ablate the placement of the cross-modal loss in CoMM-VL and the depth of the fusion encoder. \rebuttal{Retrieval is averaged over MS-COCO and Flickr30k.}}
        \vspace{-0.5em}
        \label{tab:ablation}
        \setlength{\tabcolsep}{3pt}
        \resizebox{\linewidth}{!}{
        \begin{NiceTabular}{lcccccccc}
            \toprule
            \Block{2-1}{Method} & \Block{2-1}{\rebuttal{Alignment}\\\rebuttal{space}} & \Block{2-1}{\rebuttal{Fusion}\\\rebuttal{layers}} & \Block{2-1}{\rebuttal{Zero-}\\\rebuttal{shot}} & \Block{2-1}{Linear\\probe} & \multicolumn{2}{c}{MM-LP} & \multicolumn{2}{c}{Retrieval} \\
            \cmidrule(lr){6-7}\cmidrule(lr){8-9}
             &  &  &  &  & {\small concat} & {\small fused} & {\small i2t} & {\small t2i} \\
            \midrule
            CoMM & \rebuttal{--} & \rebuttal{1} & 33.6 & 73.9 & 64.4 & 64.1 & 33.7 & 24.0 \\
            \rebuttal{CoMM} & \rebuttal{--} & \rebuttal{2} & 35.1 & 73.4 & 63.7 & 63.1 & 33.7 & 24.8 \\
            \midrule
            \rebuttal{CoMM + CLIP} & \rebuttal{native} & \rebuttal{1} & 37.1 & 71.5 & 63.3 & 64.2 & 37.6 & 28.3 \\
            \midrule
            \rebuttal{CoMM-VL} & \rebuttal{fused} & \rebuttal{1} & \rebuttal{\textbf{41.8}} & \rebuttal{\textbf{74.2}} & \rebuttal{63.6} & \rebuttal{64.1} & \rebuttal{50.1} & \rebuttal{36.5} \\
            \oursrow
            CoMM-VL & \rebuttal{fused} & \rebuttal{2} & \rebuttal{41.5} & \rebuttal{\textbf{74.2}} & \rebuttal{63.8} & \rebuttal{63.7} & \rebuttal{\textbf{51.0}} & \rebuttal{\textbf{37.5}} \\
            \bottomrule
        \end{NiceTabular}
        }
    \end{minipage}
    \vspace{-0.5em}
\end{wraptable}

We ablate the key components in {\small\method{}} compared to {\small CoMM}, in particular its cross-modal alignment objective and the fusion encoder. In these experiments, we test two settings for MM evaluations: we either concatenate \rebuttal{the image and text encoder outputs taken before the fusion module} ("concat") or we use the multimodal fused readout ("fused"). 
In Table~\ref{tab:ablation}, we show that adding a cross-modal objective to {\small CoMM} in the encoder's native space improves zero-shot and image retrieval performance (cross-modal tasks), while preserving the MM performance in the fused representation but degrades the linear probe performance. Interestingly, adding this term makes the fused representation richer compared to concat while being of smaller dimension ($512d$ vs $1024d$ for concat). A deeper fusion module (2-layer Transformer) is beneficial for zero-shot and image-retrieval tasks while slightly degrading MM and LP performance. {\small\method{}} is the best trade-off offering good performance across all tasks and enjoying good fused representation on MM tasks thanks to the cross-modal objective placed in the multimodal space. \rebuttal{We provide further ablations in~\autoref{sec:appendix:ablation_readout} and~\autoref{sec:appendix:ablation_architecture}.}

\section{Conclusion}
\label{sec:conclusion}

In this work, we have investigated the robustness of VLMs to vision-language data misalignment that naturally exists in real-world datasets. While it should be at the core of multimodal learning, we showed in controlled experiments that state-of-the-art models (such as {\small CLIP}) are very sensitive to the misalignment gap which induces poor multimodal representations when pretrained on low-aligned data. On the other hand, we verified our prediction that modeling other multimodal interactions such as synergy and uniqueness using {\small CoMM}'s architecture significantly increases the downstream performance on vision-language tasks. Nonetheless, we identified a key limitation in {\small CoMM}'s design that highly limits its performance on cross-modal tasks such as zero-shot classification or image-text retrieval. We provided a simple fix, namely {\small\method{}}, in the original loss function by adding a cross-modal alignment term in the fused space to align both the vision and the language space at training time. This design provided an important boost on cross-modal tasks while preserving the multimodal capacity of the original architecture. We assessed the performance of {\small\method{}} at scale using 402M pairs and across a large suite of in-domain and out-of-domain vision-language tasks, and found that it \rebuttal{either matches or outperforms the strongest models compared on every task} at a matched training budget. 

\vspace{0.5em}
\noindent\textbf{Limitations and future work.} There are several limitations in this work. First, {\small CoMM}'s computational cost is higher at training time (but not inference) compared to {\small CLIP} because it requires two augmented image-text pairs for each sample and {\small\method{}} still inherits this additional cost. An important direction for future work is to investigate teacher-student architectures to lower this computational cost. Second, studying the scaling of {\small\method{}} as we increase the dataset size/model size/training time even further would be very valuable to validate the framework with frontier VLMs. It is now possible with the availability of web-scale open datasets (such as {\small LAION}). Finally, we envision that adding other modalities such as audio or videos~\citep{zhu2024languagebind} to {\small CoMM}'s training would further improve its multimodal representations, and we leave this for future work.

\ifreview \else
\section*{Acknowledgments}
\vspace{-0.5em}
This work was granted access to the HPC resources of IDRIS under the allocations A0201016980, A0201017542, A0211016979 and A0211018348 made by GENCI.
\fi

\section*{Ethics statement}
\vspace{-0.5em}
This work adheres to the ICLR Code of Ethics. Our study does not involve human subjects, and we did not collect any new data or personally identifiable information. All experiments use publicly available benchmarks, which we use in accordance with their respective licenses and terms of use. We acknowledge that these benchmarks may contain biases inherited from their original data sources, and our results should be interpreted with this in mind. We have no conflicts of interest to declare.

\section*{Reproducibility statement}
\vspace{-0.5em}
To ensure the reproducibility of our work, we have used publicly available datasets. Section~\ref{sec:exp_setup} and Appendix~\ref{sec:implementation_details}
describe neural network architectures, data augmentation strategies, and experimental
settings used in all our experiments. Our code will be made available on GitHub and the pre-trained weights will be released.

\section*{AI use statement}
\vspace{-0.5em}
In this work, we \textbf{did not} use generative AI tools for generating data, developing theoretical models, formulating or proving mathematical claims, proposing hypotheses, designing experiments, implementing methods, translation, data cleaning, data analysis, or interpreting results. We used generative AI tools to proofread the manuscript for grammar, spelling, and readability, and to assist in creating code for some of the figures. \textbf{We have reviewed all AI-assisted work}: all suggested edits were reviewed and accepted or revised by the authors, and all plotting code was checked by the authors to ensure the figures accurately reflect our experimental results. We take responsibility for the final content of this manuscript, including text, claims, or artifacts produced with the aid of generative AI.

\bibliography{bib}
\bibliographystyle{iclr2027_conference}

\newpage
\appendix
\section{Appendix}
\label{sec:appendix}
This appendix is organized in three parts. \autoref{sec:implementation_details} gives the
experimental setup: the baselines, the pre-training recipe they share and the evaluation protocols.
\autoref{sec:appendix:per_dataset} breaks the four summary columns of
\autoref{tab:pretrain_cc12m_laion_coco} down dataset by dataset, in both its {\small CC12M} and its
{\small LAION-COCO} panel. \autoref{sec:appendix:analyses} reports experiments that correspond to no column of
the main tables.
\vspace{4em}
\begingroup
\etocsettocstyle{}{}
\etocsetnexttocdepth{subsubsection}
\localtableofcontents
\endgroup

\vspace{2em}

\subsection{Experimental setup}
\label{sec:implementation_details}

\autoref{sec:appendix:baselines} describes the compared methods,
\autoref{sec:appendix:training_details} the recipe they are all trained under, and
\autoref{sec:appendix:eval_protocols} the protocols every number in this appendix is measured with.

\subsubsection{Baselines}
\label{sec:appendix:baselines}

Six methods are compared: {\small CLIP}, {\small SLIP}, {\small SigLIP}, {\small TIPS}, {\small CoMM} and \method{}. All are pre-trained by us,
from scratch, under the recipe of \autoref{sec:appendix:training_details}. Each keeps
the loss weights of its own formulation: {\small SLIP} weights its self-supervised term at $1.0$ against the
contrastive one, and {\small TIPS} weights its contrastive, DINO and iBOT terms at $1.0$, $1.0$ and $2.0$,
with an EMA teacher and centering of the teacher targets. {\small SigLIP} is the one method that needs
gradient clipping, a global-norm clip at $1.0$, to stay stable at this learning rate. The {\small CC12M}
tables also carry a {\small CLIP}$^\dagger$ row, which is the same {\small CLIP} trained with the SimCLR image
augmentations, since plain {\small CLIP} over-fits early on a corpus of this size.

\subsubsection{Training details}
\label{sec:appendix:training_details}

Every model is pre-trained under one recipe: the encoders, the optimizer, the learning-rate schedule
and the global batch size are the same for all six, so that a difference in the results follows from
the objective and from the pre-training corpus rather than from the training budget.
\autoref{tab:appendix_training_details} lists the settings, and the only per-method deviations are the
ones given in \autoref{sec:appendix:baselines}. What follows the corpus is the number of steps, 50k on
the {\small CC12M} splits and 100k on {\small LAION-COCO}, with the warmup and drop phases as fixed fractions of it.

Training runs on 64 H100s with a local batch of 256, thus a global batch size of $16{,}384$ using a
peak learning rate of $5 \times 10^{-4}$.

Weight decay applies to the weight matrices only. Every parameter of at most one dimension is
excluded, which covers the biases, the normalization gains and the learnable logit scale, and so are
the learned input tokens that are not one-dimensional: the CLS tokens, the register tokens and the
per-modality position tables of the fusion module. The position embeddings of the two backbones are
not excluded.

\begin{table*}[t]
\centering
\caption{\textbf{Training hyperparameters.} Settings for every model pre-trained in this work, on the
CC12M alignment splits and on LAION-COCO. The settings of the other baselines that differ from this
recipe are given in the text.}
\label{tab:appendix_training_details}
\small
\begin{tabular}{lcc}
\toprule
\textbf{Hyperparameter} & \textbf{CC12M} & \textbf{LAION-COCO} \\
\midrule
\multicolumn{3}{l}{\textit{Data}} \\
Image--text pairs               & 3M per split, 9M full & 402M \\
Captions                        & original web alt-text & original web alt-text \\
Image crop scale                & $[0.9, 1.0]$ & $[0.9, 1.0]$ \\
\quad CoMM augmented views      & $[0.08, 1.0]$ & $[0.08, 1.0]$ \\
\midrule
\multicolumn{3}{l}{\textit{Model} } \\
Image encoder                   & ViT-B/16 & ViT-B/16 \\
Text encoder                    & 12 layers, width 512 & 12 layers, width 512 \\
Context length / vocabulary     & 77 / 49{,}408 & 77 / 49{,}408 \\
Embedding dimension             & 512 & 512 \\
Initialization                  & from scratch & from scratch \\
\midrule
\multicolumn{3}{l}{\textit{Optimization}} \\
Optimizer                       & AdamW & AdamW \\
$\beta_1, \beta_2$              & $0.9$, $0.98$ & $0.9$, $0.98$ \\
$\epsilon$                      & $10^{-6}$ & $10^{-6}$ \\
Peak learning rate              & $5 \times 10^{-4}$ & $5 \times 10^{-4}$ \\
Weight decay                    & $0.2$ & $0.2$ \\
Weight decay exclusions         & biases, norms, learned tokens & biases, norms, learned tokens \\
LR schedule                     & WSD & WSD \\
Warmup steps                    & 2{,}500 ($5\%$) & 5{,}000 ($5\%$) \\
Drop phase steps                & 7{,}500 ($15\%$) & 15{,}000 ($15\%$) \\
Gradient clipping               & NA & NA \\
Local batch size                & 256 & 256 \\
Global batch size               & 16{,}384 & 16{,}384 \\
Training steps                  & 50k & 100k \\
Samples seen                    & 819M & 1.64B \\
Precision                       & bfloat16 mixed & bfloat16 mixed \\
Hardware                        & 64 $\times$ H100 & 64 $\times$ H100 \\
\midrule
\multicolumn{3}{l}{\textit{Fusion module}} \\
projection head            & $512 \rightarrow 4096 \rightarrow 256$ & $512 \rightarrow 4096 \rightarrow 256$ \\
CoMM objective temperature                & $0.1$ & $0.1$ \\
alignment temperature \rebuttal{(\method{})} & $0.01$ & $0.01$ \\
alignment space \rebuttal{(\method{})} & fused & fused \\
fusion input \rebuttal{(CoMM / \method{})} & \rebuttal{pooled / pooled} & \rebuttal{pooled / unpooled} \\
fusion depth \rebuttal{(CoMM / \method{})} & \rebuttal{1 / 2 layers} & \rebuttal{1 / 2 layers} \\
\rebuttal{text masking probability (CoMM / \method{})} & \rebuttal{$0.15$ / $0.15$} & \rebuttal{$0.15$ / $0$} \\
\rebuttal{attention normalization (CoMM / \method{})} & \rebuttal{no / no} & \rebuttal{no / yes} \\
\bottomrule
\end{tabular}
\end{table*}

\subsubsection{Evaluation protocols}
\label{sec:appendix:eval_protocols}

Every number reported in this appendix comes from the final checkpoint of the corresponding run, on a
single seed, and is measured on frozen features.

\paragraph{Zero-shot classification.} The three ImageNet robustness variants share ImageNet-1k's
label space and are scored with its class names and its 80-template prompt ensemble, over the subset
of classes each one covers. The nine fine-grained datasets use the test splits of~\cite{coop} with a
single handcrafted prompt per dataset, which is what makes their numbers comparable with published
ones.

\paragraph{Linear probes.} Each probe is a linear classifier fit on frozen features, one per task,
with its regularization strength selected on the validation split. The visual probe reads the native
CLS token, except for \method{} on {\small LAION-COCO}: that model fuses unpooled tokens, which leaves its
backbone CLS untrained, so its row is probed in the fused space instead \rebuttal{(see~\autoref{sec:appendix:ablation_readout})}. The multimodal probe reads the
concatenated \rebuttal{image and text encoder outputs} for every model except \method{}, which is read
in its $512$-d fused space. \rebuttal{The concatenation is the projected $[z_I;z_T]$ ($1024$-d) for the dual encoders, and the pooled backbone features taken before the fusion module ($768+512=1280$-d) for {\small CoMM}.} Each multimodal task keeps the metric its own literature uses, so the
five-task average mixes accuracy, AUROC and macro-F1 and is a summary rather than a quantity with a
unit.

\paragraph{Retrieval.} Both datasets use their Karpathy test split, and retrieval is reported at
Recall@$1$ in each direction over the full test set, with no re-ranking.

\subsection{Per-dataset results}
\label{sec:appendix:per_dataset}
\label{sec:appendix:zs_detail}

The four sections below give the per-dataset breakdown of the four summary columns of
\autoref{tab:pretrain_cc12m_laion_coco}, for both of its panels: IN-var in
\autoref{sec:appendix:in_variants}, FG in \autoref{sec:appendix:finegrained}, MM-LP in
\autoref{sec:appendix:mm_probe} and retrieval in \autoref{sec:appendix:retrieval_detail}.

\subsubsection{Zero-shot on the ImageNet robustness variants}
\label{sec:appendix:in_variants}

\autoref{tab:appendix_in_variants} breaks the IN-var column down over ImageNet-R, ImageNet-Sketch and
ImageNetV2. Each is scored over the subset of ImageNet-1k classes it covers, so the three columns do
not cover the same class set and are best compared within a column.

\begin{table}[ht]
    \centering
    \caption{\textbf{Zero-shot top-1 on three ImageNet robustness variants.} Per-dataset breakdown of
    the IN-var column of \autoref{tab:pretrain_cc12m_laion_coco}. Best per column and panel in
    \textbf{bold}, second \underline{underlined}.}
    \label{tab:appendix_in_variants}
    \begingroup
    \providecolor{ours_blue}{RGB}{232,240,254}
    \providecommand{\oursrow}{\rowcolor{ours_blue}}
    \setlength{\tabcolsep}{6pt}
    \begin{tabular}{lcccc}
        \toprule
        Method & IN-R & IN-Sketch & IN-V2 & Avg \\
        \midrule
        \multicolumn{5}{l}{\emph{CC12M, 50k steps}} \\
        CLIP & 35.5 & 17.9 & 22.7 & 25.4 \\
        CLIP$^\dagger$ & \underline{49.6} & \underline{28.2} & \underline{33.3} & \underline{37.0} \\
        SigLIP & 32.0 & 16.4 & 21.9 & 23.4 \\
        SLIP & 42.0 & 22.1 & 29.1 & 31.1 \\
        TIPS & 49.2 & 26.4 & 31.8 & 35.8 \\
        CoMM & 35.7 & 23.6 & 28.9 & 29.4 \\
        \oursrow
        \method{} & \rebuttal{\textbf{54.8}} & \rebuttal{\textbf{31.6}} & \rebuttal{\textbf{35.6}} & \rebuttal{\textbf{40.7}} \\
        \midrule
        \multicolumn{5}{l}{\emph{LAION-COCO, 100k steps}} \\
        CLIP & 68.2 & 44.8 & 49.1 & 54.0 \\
        SigLIP & 69.7 & 45.9 & 50.1 & 55.2 \\
        SLIP & 65.7 & 40.8 & 49.1 & 51.9 \\
        TIPS & \underline{71.2} & \underline{47.0} & \underline{50.8} & \underline{56.4} \\
        CoMM & 45.2 & 31.7 & 33.7 & 36.9 \\
        \oursrow
        \method{} & \textbf{73.3} & \textbf{49.7} & \textbf{51.2} & \textbf{58.1} \\
        \bottomrule
    \end{tabular}
    \endgroup
\end{table}

\subsubsection{Zero-shot on the fine-grained datasets}
\label{sec:appendix:finegrained}

\autoref{tab:appendix_finegrained} breaks the FG column down over its nine datasets. The gains are
not carried by a few datasets: on {\small CC12M}, \method{} \rebuttal{is best on five of the nine and second on
three others}.

\begin{table}[ht]
    \centering
    \caption{\textbf{Zero-shot top-1 on nine fine-grained classification datasets.} Per-dataset
    breakdown of the FG column of \autoref{tab:pretrain_cc12m_laion_coco}. Best per column and panel
    in \textbf{bold}, second \underline{underlined}.}
    \label{tab:appendix_finegrained}
    \begingroup
    \providecolor{ours_blue}{RGB}{232,240,254}
    \providecommand{\oursrow}{\rowcolor{ours_blue}}
    \setlength{\tabcolsep}{3pt}
    \resizebox{\linewidth}{!}{
    \begin{tabular}{lcccccccccc}
        \toprule
        Method & Caltech & Pets & Cars & Flowers & Food & Aircraft & SUN397 & DTD & UCF101 & Avg \\
        \midrule
        \multicolumn{11}{l}{\emph{CC12M, 50k steps}} \\
        CLIP & 56.9 & 45.0 & 10.9 & 25.3 & 26.7 & 1.9 & 30.1 & 11.6 & 24.6 & 25.9 \\
        CLIP$^\dagger$ & 71.7 & 47.8 & 16.4 & \underline{30.5} & 36.1 & \underline{2.7} & 36.4 & \textbf{17.9} & 27.2 & 31.8 \\
        SigLIP & 52.5 & 38.7 & 8.2 & 22.7 & 22.3 & 2.6 & 27.2 & 10.8 & 22.1 & 23.0 \\
        SLIP & 67.9 & 45.6 & 13.6 & 25.7 & 34.6 & 1.6 & 36.1 & 13.1 & 27.6 & 29.5 \\
        TIPS & 70.3 & \underline{54.5} & \underline{17.2} & 27.7 & \underline{38.5} & 1.7 & 38.3 & 13.1 & 28.6 & \underline{32.2} \\
        CoMM & \textbf{77.6} & 45.7 & 9.8 & 25.8 & 36.1 & \textbf{3.1} & \underline{44.0} & 11.7 & \textbf{32.9} & 31.9 \\
        \oursrow
        \method{} & \rebuttal{\underline{77.3}} & \rebuttal{\textbf{61.4}} & \rebuttal{\textbf{21.0}} & \rebuttal{\textbf{32.8}} & \rebuttal{\textbf{45.0}} & \rebuttal{2.5} & \rebuttal{\textbf{44.9}} & \rebuttal{\underline{14.2}} & \rebuttal{\underline{32.6}} & \rebuttal{\textbf{36.9}} \\
        \midrule
        \multicolumn{11}{l}{\emph{LAION-COCO, 100k steps}} \\
        CLIP & 91.8 & \textbf{82.3} & 77.8 & \textbf{55.8} & 70.7 & 8.9 & \underline{62.7} & \underline{47.5} & 56.4 & 61.6 \\
        SigLIP & \underline{93.0} & \underline{82.2} & \underline{79.1} & 53.8 & 70.3 & \textbf{11.6} & 62.2 & 44.2 & 55.8 & 61.4 \\
        SLIP & 92.9 & 78.5 & 77.6 & 53.7 & 71.1 & 9.2 & 62.4 & 46.1 & 55.7 & 60.8 \\
        TIPS & \textbf{93.6} & 81.1 & 78.0 & \underline{55.5} & \textbf{72.8} & \underline{9.8} & 62.1 & 43.7 & \textbf{60.8} & \underline{61.9} \\
        CoMM & 84.3 & 45.0 & 57.6 & 30.6 & 48.2 & 8.5 & 51.9 & 42.3 & 44.4 & 45.9 \\
        \oursrow
        \method{} & 92.3 & 82.0 & \textbf{81.7} & 53.8 & \underline{72.5} & \underline{9.8} & \textbf{62.9} & \textbf{47.7} & \underline{57.9} & \textbf{62.3} \\
        \bottomrule
    \end{tabular}
    }
    \endgroup
\end{table}

\subsubsection{Multimodal linear probe}
\label{sec:appendix:mm_probe}

\autoref{tab:appendix_mm_per_dataset} breaks the MM-LP column down over its five tasks. The average
is not driven by a single one, but Fashion-Gen is close to saturation for every model at both scales
and so compresses the differences the other four show: on {\small CC12M} the spread between the weakest and
the strongest row is $1.7$ points on Fashion-Gen against \rebuttal{$10.2$} on Hateful Memes and $9.8$ on
MM-IMDb.

\begin{table}[ht]
    \centering
    \caption{\textbf{Per-dataset multimodal linear-probe results.} Per-task breakdown of the MM-LP column of \autoref{tab:pretrain_cc12m_laion_coco}. Metrics: AUROC on Hateful Memes, macro-F1 on MM-IMDb, top-1 accuracy on SNLI-VE and Fashion-Gen, soft VQA accuracy over the $3{,}129$-answer vocabulary on VQAv2. Every row is probed on the concatenated \rebuttal{image and text encoder outputs} except \method{}, which is probed in its $512$-d fused space. \rebuttal{The concatenation is the projected $[z_I;z_T]$ ($1024$-d) for the dual encoders and the pooled backbone features taken before the fusion module ($768+512=1280$-d) for {\small CoMM}.} Best per column and panel in \textbf{bold}, second \underline{underlined}.}
    \label{tab:appendix_mm_per_dataset}
    \begingroup
    \providecolor{ours_blue}{RGB}{232,240,254}
    \providecommand{\oursrow}{\rowcolor{ours_blue}}
    \setlength{\tabcolsep}{6pt}
    \resizebox{\linewidth}{!}{
    \begin{tabular}{lcccccc}
        \toprule
        Method & Fashion-Gen & Hateful Memes & MM-IMDb & SNLI-VE & VQAv2 & Avg \\
        \midrule
        \multicolumn{7}{l}{\emph{CC12M, 50k steps}} \\
        CLIP & 95.6 & 56.2 & 40.6 & 56.8 & 51.4 & 60.1 \\
        CLIP$^\dagger$ & 95.7 & 59.4 & 44.8 & 55.3 & 51.8 & 61.4 \\
        SigLIP & 94.7 & 56.7 & 38.6 & 56.2 & 50.8 & 59.4 \\
        SLIP & \underline{96.0} & 58.1 & 43.7 & 56.6 & 53.2 & 61.5 \\
        TIPS & 95.8 & 55.2 & 45.2 & 56.5 & \underline{53.3} & 61.2 \\
        CoMM & \textbf{96.4} & \underline{63.3} & \textbf{48.4} & \underline{59.2} & \textbf{54.6} & \textbf{64.4} \\
        \oursrow
        \method{} & \rebuttal{94.7} & \rebuttal{\textbf{65.4}} & \rebuttal{\underline{46.6}} & \rebuttal{\textbf{60.2}} & \rebuttal{51.8} & \rebuttal{\underline{63.7}} \\
        \midrule
        \multicolumn{7}{l}{\emph{LAION-COCO, 100k steps}} \\
        CLIP & \underline{97.3} & 63.8 & 54.7 & 60.3 & \underline{56.2} & 66.5 \\
        SigLIP & 97.0 & 65.2 & 54.0 & 60.5 & \underline{56.2} & 66.6 \\
        SLIP & \underline{97.3} & 64.1 & \underline{55.1} & 60.1 & \underline{56.2} & 66.5 \\
        TIPS & 97.2 & 62.9 & 54.7 & 60.5 & \textbf{56.5} & 66.4 \\
        CoMM & \textbf{97.6} & \textbf{66.2} & \textbf{55.7} & \underline{61.0} & 55.4 & \textbf{67.2} \\
        \oursrow
        \method{} & 97.1 & \underline{65.5} & 54.6 & \textbf{62.3} & 55.4 & \underline{67.0} \\
        \bottomrule
    \end{tabular}
    }
    \endgroup
\end{table}

\subsubsection{Image-text retrieval}
\label{sec:appendix:retrieval_detail}

\autoref{tab:appendix_retrieval_per_dataset} breaks the i2t and t2i columns down over {\small MS-COCO}, Flickr30k, \rebuttal{{\small DOCCI}, and {\small IIW-500}}. Recall is uniformly higher on Flickr30k, whose Karpathy test gallery holds a fifth of the images, but the two datasets separate the methods the same way: the two strongest rows of a panel are the same pair on both datasets and in both directions, and {\small CoMM}'s weakness on cross-modal tasks is as visible on one as on the other ($29.1$ i2t on {\small MS-COCO} and $50.2$ on Flickr30k at {\small LAION} scale, against \method{}'s $52.0$ and $79.2$).

\rebuttal{
The additional long-caption datasets, {\small DOCCI} and {\small IIW-500}, further support these observations. On {\small CC12M}, \method{} consistently outperforms all baselines across both datasets and retrieval directions, with particularly large gains on {\small IIW-500} (up to $5.2$ points over {\small TIPS}). At {\small LAION-COCO} scale, results are more mixed: \method{} achieves the best t2i performance on both datasets and ties with {\small TIPS} on {\small DOCCI} i2t, while {\small SigLIP} leads on {\small IIW-500} i2t. Overall, \method{} remains competitive across both standard and long-caption retrieval, while the original {\small CoMM} continues to lag behind.}

\begin{table}[ht]
    \centering
    \caption{\textbf{Per-dataset image-text retrieval.} Recall@$1$ on MS-COCO, Flickr30k, DOCCI, and IIW-500. These results are behind the i2t and t2i columns of \autoref{tab:pretrain_cc12m_laion_coco}, which report the mean of the four datasets. i2t is image-to-text, t2i text-to-image, both over the full test set of each dataset with no re-ranking. Average is the arithmetic mean across the four datasets. Best per column and panel in \textbf{bold}, second \underline{underlined}.}
    \label{tab:appendix_retrieval_per_dataset}
    \begingroup
    \providecolor{ours_blue}{RGB}{232,240,254}
    \providecommand{\oursrow}{\rowcolor{ours_blue}}
    \setlength{\tabcolsep}{8pt}
    \begin{tabular}{lcccccccccc}
        \toprule
        \multirow{2}{*}{Method}
        & \multicolumn{2}{c}{MS-COCO}
        & \multicolumn{2}{c}{Flickr30k}
        & \multicolumn{2}{c}{DOCCI}
        & \multicolumn{2}{c}{IIW-500}
        & \multicolumn{2}{c}{Average} \\
        \cmidrule(lr){2-3}\cmidrule(lr){4-5}
        \cmidrule(lr){6-7}\cmidrule(lr){8-9}
        \cmidrule(lr){10-11}
        & {\small i2t} & {\small t2i}
        & {\small i2t} & {\small t2i}
        & {\small i2t} & {\small t2i}
        & {\small i2t} & {\small t2i}
        & {\small i2t} & {\small t2i} \\
        \midrule
        \multicolumn{11}{l}{\emph{CC12M, 50k steps}} \\
        CLIP & 22.9 & 15.0 & 44.8 & 29.9 & 26.5 & 24.9 & 52.4 & 52.2 & 36.7 & 30.5 \\
        CLIP$^\dagger$ & 29.4 & 20.7 & 53.6 & 38.4 & 32.5 & 32.9 & 64.4 & 66.0 & 45.0 & 39.5 \\
        SigLIP & 20.9 & 13.5 & 38.4 & 26.9 & 22.6 & 21.2 & 50.6 & 46.6 & 33.1 & 27.1 \\
        SLIP & 32.5 & 21.3 & 57.4 & 40.8 & 35.1 & 34.7 & 65.4 & 66.2 & 47.6 & 40.8 \\
        TIPS & \underline{35.2} & \underline{23.9} & \underline{62.5} & \underline{45.6} & \underline{38.6} & \underline{38.4} & \underline{68.6} & \underline{70.2} & \underline{51.2} & \underline{44.5} \\
        CoMM & 23.1 & 16.5 & 44.2 & 31.5 & 22.2 & 23.1 & 51.8 & 57.8 & 35.3 & 32.2 \\
        \oursrow
        \method{} & \rebuttal{\textbf{37.7}} & \rebuttal{\textbf{26.2}} & \rebuttal{\textbf{64.2}} & \rebuttal{\textbf{48.9}} & \rebuttal{\textbf{40.7}} & \rebuttal{\textbf{40.3}} & \rebuttal{\textbf{73.8}} & \rebuttal{\textbf{72.0}} & \rebuttal{\textbf{54.1}} & \rebuttal{\textbf{46.9}} \\
        \midrule
        \multicolumn{11}{l}{\emph{LAION-COCO, 100k steps}} \\
        CLIP & 49.6 & 33.2 & 78.3 & 59.0 & 61.0 & 59.0 & 90.4 & 87.4 & 69.6 & 59.7 \\
        SigLIP & \underline{50.7} & 34.1 & 77.2 & 60.3 & \underline{61.9} & 60.0 & \textbf{92.4} & 88.8 & 70.5 & 60.8 \\
        SLIP & 50.5 & 32.8 & 75.7 & 58.3 & \underline{61.9} & 59.3 & 90.0 & \underline{89.6} & 69.5 & 60.0 \\
        TIPS & \textbf{52.0} & \textbf{35.0} & \underline{79.1} & \textbf{61.5} & \textbf{63.3} & \underline{62.2} & \underline{90.8} & 88.6 & \textbf{71.3} & \underline{61.8} \\
        CoMM & 29.1 & 17.9 & 50.2 & 32.4 & 34.3 & 30.4 & 72.2 & 69.0 & 46.5 & 37.4 \\
        \oursrow
        \method{} & \textbf{52.0} & \underline{34.8} & \textbf{79.2} & \underline{60.9} & \textbf{63.3} & \textbf{62.7} & 90.4 & \textbf{89.8} & \underline{71.2} & \textbf{62.0} \\
        \bottomrule
    \end{tabular}
    \endgroup
\end{table}

\subsection{Additional analyses}
\label{sec:appendix:analyses}

\subsubsection{\rebuttal{Statistics and random samples of the alignment splits}}
\label{sec:appendix:split_stats}

\begin{figure}[p]
    \centering
    \rebuttal{{\small\textit{LowAlign} (alignment scores from 0.15 to 0.23)}}\par\vspace{2pt}
    \begingroup\setlength{\tabcolsep}{2pt}\renewcommand{\arraystretch}{1}
\begin{tabular}{>{\raggedright\arraybackslash}p{0.185\linewidth}>{\raggedright\arraybackslash}p{0.185\linewidth}>{\raggedright\arraybackslash}p{0.185\linewidth}>{\raggedright\arraybackslash}p{0.185\linewidth}>{\raggedright\arraybackslash}p{0.185\linewidth}}
\parbox[b][0.54\linewidth][c]{\linewidth}{\centering\includegraphics[width=\linewidth,height=0.54\linewidth,keepaspectratio]{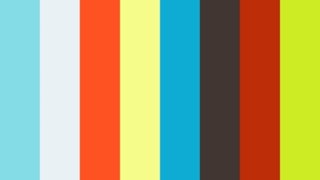}} & \parbox[b][0.54\linewidth][c]{\linewidth}{\centering\includegraphics[width=\linewidth,height=0.54\linewidth,keepaspectratio]{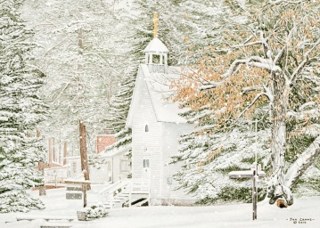}} & \parbox[b][0.54\linewidth][c]{\linewidth}{\centering\includegraphics[width=\linewidth,height=0.54\linewidth,keepaspectratio]{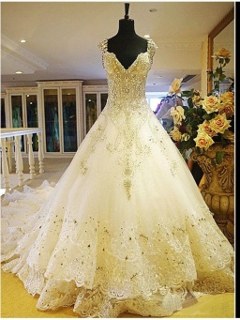}} & \parbox[b][0.54\linewidth][c]{\linewidth}{\centering\includegraphics[width=\linewidth,height=0.54\linewidth,keepaspectratio]{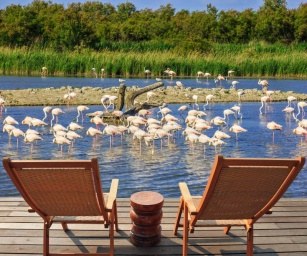}} & \parbox[b][0.54\linewidth][c]{\linewidth}{\centering\includegraphics[width=\linewidth,height=0.54\linewidth,keepaspectratio]{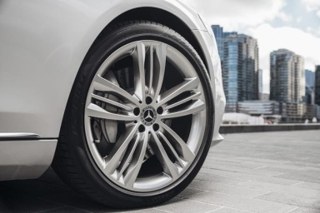}} \\
\tiny Second Annual Targeted Individual Day, a Global Event (Full-Length Documentary) - electronic harassment & \tiny ALL IS WELL by \textless{}PERSON\textgreater{} & \tiny Beauty and the Beast Wedding Dress & \tiny Lounge chairs for monitoring the flamingos stock photography & \tiny The base car now rolls on 19-inch alloy wheels. \\[3pt]
\parbox[b][0.54\linewidth][c]{\linewidth}{\centering\includegraphics[width=\linewidth,height=0.54\linewidth,keepaspectratio]{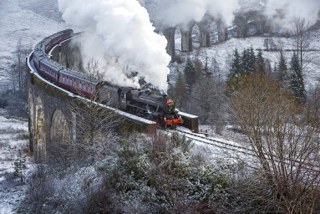}} & \parbox[b][0.54\linewidth][c]{\linewidth}{\centering\includegraphics[width=\linewidth,height=0.54\linewidth,keepaspectratio]{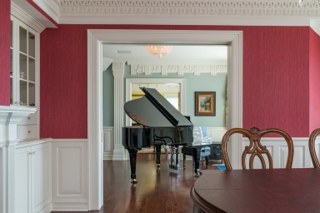}} & \parbox[b][0.54\linewidth][c]{\linewidth}{\centering\includegraphics[width=\linewidth,height=0.54\linewidth,keepaspectratio]{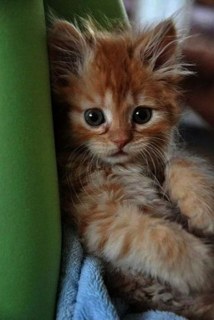}} & \parbox[b][0.54\linewidth][c]{\linewidth}{\centering\includegraphics[width=\linewidth,height=0.54\linewidth,keepaspectratio]{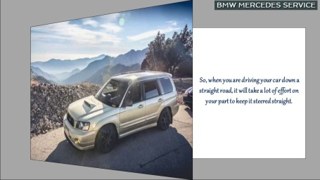}} & \parbox[b][0.54\linewidth][c]{\linewidth}{\centering\includegraphics[width=\linewidth,height=0.54\linewidth,keepaspectratio]{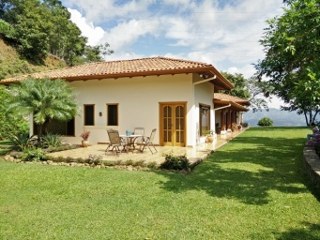}} \\
\tiny Glenfinnan Railway Viaduct, part of the West Highland Line, Glenfinnan, Loch Shiel, Highlands, Scotland, United Kingdom, Europe & \tiny The plasterwork in the home, including the musical note moldings in the music room, was done by the same artisan that did the plastering in the Governor's Mansion, which is just four houses down the road. & \tiny Cute But Deadly Animals Videos, Cute Cartoon Animals Illustration this Cute Kittens And Funny Kitten Videos Compilation 2016 under Cute Pictures Of Real Animals & \tiny So, when you are driving your car down a straight road, it will take a lot of effort on your part to keep it steered straight. & \tiny For Sale, dream house, 400 m2 with a beautiful view, pool, terrace, sundeck and a 7,290 m2 large tropical garden \\[3pt]
\end{tabular}
\endgroup

    \par\vspace{2pt}
    \rebuttal{{\small\textit{MediumAlign} (alignment scores from 0.23 to 0.26)}}\par\vspace{2pt}
    \begingroup\setlength{\tabcolsep}{2pt}\renewcommand{\arraystretch}{1}
\begin{tabular}{>{\raggedright\arraybackslash}p{0.185\linewidth}>{\raggedright\arraybackslash}p{0.185\linewidth}>{\raggedright\arraybackslash}p{0.185\linewidth}>{\raggedright\arraybackslash}p{0.185\linewidth}>{\raggedright\arraybackslash}p{0.185\linewidth}}
\parbox[b][0.54\linewidth][c]{\linewidth}{\centering\includegraphics[width=\linewidth,height=0.54\linewidth,keepaspectratio]{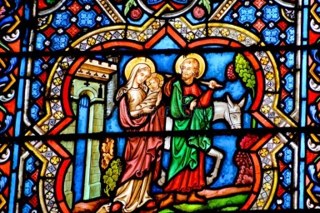}} & \parbox[b][0.54\linewidth][c]{\linewidth}{\centering\includegraphics[width=\linewidth,height=0.54\linewidth,keepaspectratio]{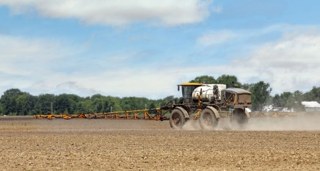}} & \parbox[b][0.54\linewidth][c]{\linewidth}{\centering\includegraphics[width=\linewidth,height=0.54\linewidth,keepaspectratio]{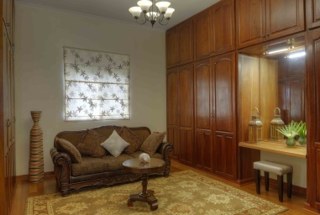}} & \parbox[b][0.54\linewidth][c]{\linewidth}{\centering\includegraphics[width=\linewidth,height=0.54\linewidth,keepaspectratio]{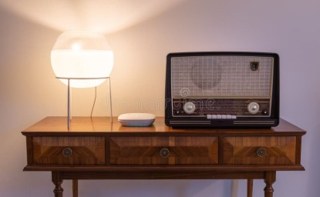}} & \parbox[b][0.54\linewidth][c]{\linewidth}{\centering\includegraphics[width=\linewidth,height=0.54\linewidth,keepaspectratio]{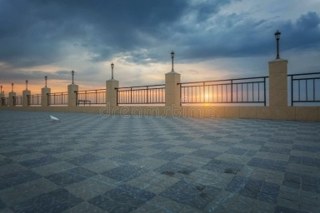}} \\
\tiny Stained glass window in the Notre Dame cathedral of Paris, & \tiny This implement sprayer is applying herbicides in the spring, before the crop has emerged from the ground. This application method is referred to as ground application. & \tiny Living Area, The Bishop's House Rwanda - All Inclusive & \tiny Modern versus old technology - new wi-fi access point next to an historic radio. Modern versus old technology - new wifi access point next to an old radio, nice stock images & \tiny Sunrise view of the embankment in Odessa city. Warm colors wide angle view of the embankment in Odessa city with white pigeon on the ground stock photos \\[3pt]
\parbox[b][0.54\linewidth][c]{\linewidth}{\centering\includegraphics[width=\linewidth,height=0.54\linewidth,keepaspectratio]{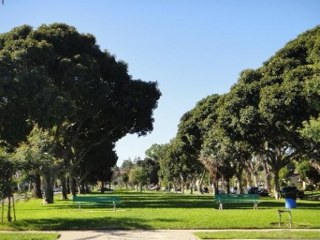}} & \parbox[b][0.54\linewidth][c]{\linewidth}{\centering\includegraphics[width=\linewidth,height=0.54\linewidth,keepaspectratio]{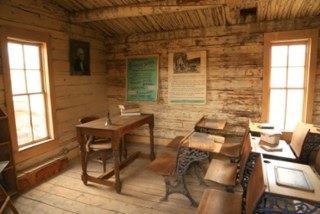}} & \parbox[b][0.54\linewidth][c]{\linewidth}{\centering\includegraphics[width=\linewidth,height=0.54\linewidth,keepaspectratio]{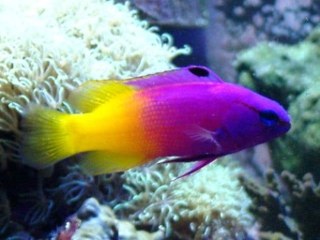}} & \parbox[b][0.54\linewidth][c]{\linewidth}{\centering\includegraphics[width=\linewidth,height=0.54\linewidth,keepaspectratio]{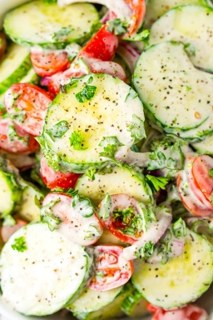}} & \parbox[b][0.54\linewidth][c]{\linewidth}{\centering\includegraphics[width=\linewidth,height=0.54\linewidth,keepaspectratio]{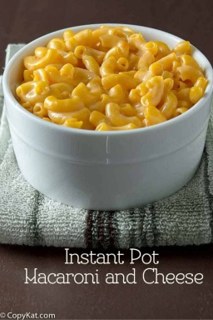}} \\
\tiny The City of Torrance almost 30 parks & \tiny An authentic one-room school house. & \tiny Fish of the Week: Royal Gramma & \tiny This Cucumber Tomato Salad is a simple and refreshing side dish that can be made with a creamy Italian dressing or a vinegar dressing. & \tiny Instant Pot Macaroni and Cheese in a white bowl. \\[3pt]
\end{tabular}
\endgroup

    \par\vspace{2pt}
    \rebuttal{{\small\textit{HighAlign} (alignment scores from 0.27 to 0.32)}}\par\vspace{2pt}
    \begingroup\setlength{\tabcolsep}{2pt}\renewcommand{\arraystretch}{1}
\begin{tabular}{>{\raggedright\arraybackslash}p{0.185\linewidth}>{\raggedright\arraybackslash}p{0.185\linewidth}>{\raggedright\arraybackslash}p{0.185\linewidth}>{\raggedright\arraybackslash}p{0.185\linewidth}>{\raggedright\arraybackslash}p{0.185\linewidth}}
\parbox[b][0.54\linewidth][c]{\linewidth}{\centering\includegraphics[width=\linewidth,height=0.54\linewidth,keepaspectratio]{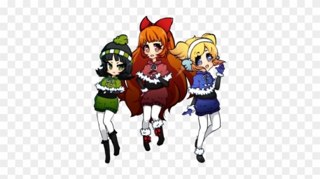}} & \parbox[b][0.54\linewidth][c]{\linewidth}{\centering\includegraphics[width=\linewidth,height=0.54\linewidth,keepaspectratio]{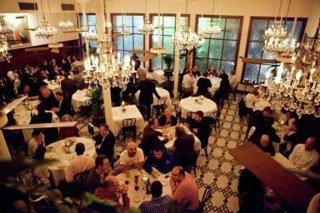}} & \parbox[b][0.54\linewidth][c]{\linewidth}{\centering\includegraphics[width=\linewidth,height=0.54\linewidth,keepaspectratio]{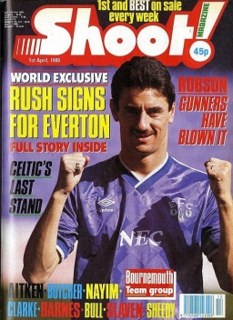}} & \parbox[b][0.54\linewidth][c]{\linewidth}{\centering\includegraphics[width=\linewidth,height=0.54\linewidth,keepaspectratio]{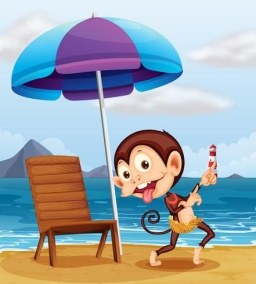}} & \parbox[b][0.54\linewidth][c]{\linewidth}{\centering\includegraphics[width=\linewidth,height=0.54\linewidth,keepaspectratio]{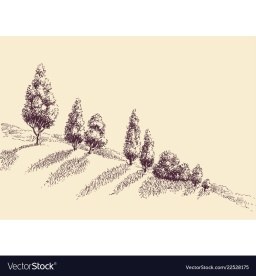}} \\
\tiny Angry, Anime, And Beautiful Image - The Powerpuff Girls \#1311784 & \tiny Main dining room at \textless{}PERSON\textgreater{}'s, 813 Bienville in New Orleans, which is marking its 100th anniversary in 2018. & \tiny Shoot magazine published it on the cover in 1989 & \tiny A monkey at the beach vector & \tiny Trees growing on a hill slope sketch \\[3pt]
\parbox[b][0.54\linewidth][c]{\linewidth}{\centering\includegraphics[width=\linewidth,height=0.54\linewidth,keepaspectratio]{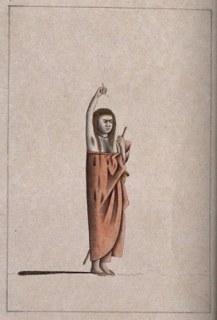}} & \parbox[b][0.54\linewidth][c]{\linewidth}{\centering\includegraphics[width=\linewidth,height=0.54\linewidth,keepaspectratio]{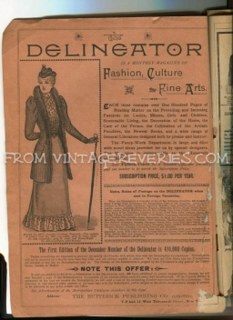}} & \parbox[b][0.54\linewidth][c]{\linewidth}{\centering\includegraphics[width=\linewidth,height=0.54\linewidth,keepaspectratio]{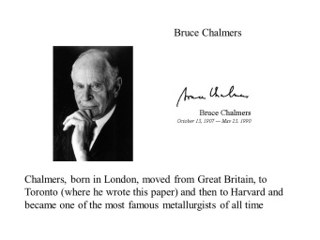}} & \parbox[b][0.54\linewidth][c]{\linewidth}{\centering\includegraphics[width=\linewidth,height=0.54\linewidth,keepaspectratio]{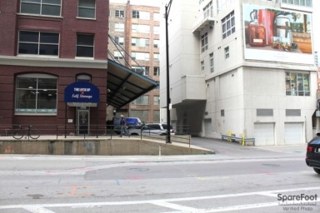}} & \parbox[b][0.54\linewidth][c]{\linewidth}{\centering\includegraphics[width=\linewidth,height=0.54\linewidth,keepaspectratio]{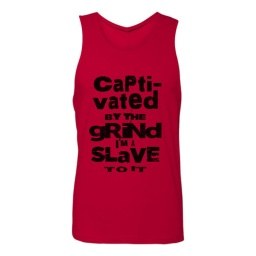}} \\
\tiny A Hindu ascetic or holy man: standing, with his right arm raised above his head. Drawing, ca. 1880 (?). & \tiny 1892 The Delineator Fashion and Fine Arts Magazine & \tiny \textless{}PERSON\textgreater{}, born in London, moved from Great Britain, to Toronto (where he wrote this paper) and then to Harvard and became one of the most famous metallurgists of all time \textless{}PERSON\textgreater{} & \tiny The Lock Up Self Storage - \textless{}PERSON\textgreater{} West Kinzie Street & \tiny Captivated By The Grind Tank Top \\[3pt]
\end{tabular}
\endgroup

    \caption{\rebuttal{\textbf{Random image-text pairs from the three alignment splits of {\small CC12M}.} Ten pairs per split, drawn uniformly at random from three {\small CC12M} shards, without filtering or ranking, each shown with its full caption. Within a split, the pairs are ordered by increasing PE-Core alignment score, from left to right and top to bottom, and the range of their scores is given in parentheses; \textless{}PERSON\textgreater{} is the anonymization token of {\small CC12M}.}}
    \label{fig:split_samples}
\end{figure}

\rebuttal{The three alignment splits of \autoref{sec:misalignment_protocol} are obtained by sorting the pairs of
{\small CC12M} by the image-text similarity of a pretrained model and cutting at the terciles. This controls the
number of samples, but properties of the data other than the correspondence between image and caption may vary with
the similarity score. In this section, we examine four of them: the dependence on the scoring model, the captions,
the image quality and the sources. \autoref{tab:appendix_split_stats} reports the statistics, and
\autoref{fig:split_samples} shows ten pairs drawn uniformly at random from each split, without filtering or ranking.}

\rebuttal{First, the splits could reflect the preferences of the model that scores them. A second model agrees with
them: about two thirds of the LowAlign and HighAlign pairs fall in the same third of the CLIP ViT-L/14 similarity
ranking, and only $7\%$ of the LowAlign pairs fall in its top third ($10\%$ of the HighAlign pairs in its bottom
third). Second, longer captions could be easier to match: caption length increases only slightly with the
similarity score, from a median of 11 words on LowAlign to 15 on HighAlign, although the captions of HighAlign more
often span several sentences ($30.5\%$ against $19.1\%$) and more often carry the wording of stock-image websites
($13.3\%$ against $5.7\%$). Third, the splits could differ in the
quality of their images: image size increases slightly from LowAlign to HighAlign ($0.48$ to $0.58$ megapixels in
median), while the aesthetic score decreases slightly ($5.02$ to $4.79$). Finally, the splits could come from
different websites, hence contain different kinds of images. The two most frequent sources are the same in the three
splits, but the splits are not identical in content: HighAlign draws more on a slide-sharing website, whose images
contain rendered text, and LowAlign more on hotel listings.}

\rebuttal{The random samples of \autoref{fig:split_samples} give a direct view of what the similarity score measures.
On HighAlign, the captions name what the image shows, often literally (``Trees growing on a hill slope sketch'', ``A
monkey at the beach vector''), or repeat the text printed on it, as for magazine covers. On MediumAlign, the captions
describe the image but add context that cannot be seen (``The City of Torrance almost 30 parks''). On LowAlign, many
captions are only loosely related to the image: titles of events or artworks (``ALL IS WELL by
\textless{}PERSON\textgreater{}''), sale listings, or sentences taken from a surrounding article. The samples also
illustrate the difference in content noted above, with more illustrations and text-bearing images on HighAlign.}

\rebuttal{These differences are small, but they show that splits based on similarity cannot fully separate
correspondence from other properties of the data. \autoref{sec:appendix:control_exp_misalign} therefore introduces a
controlled experiment in which only the correspondence changes.}

\begin{table}[t]
    \centering
    \caption{\rebuttal{\textbf{Statistics of the three {\small CC12M} alignment splits.} Measured on 3{,}657 pairs
    from three {\small CC12M} shards, assigned to the splits with the tercile cuts of the full score distribution. CLIP
    ViT-L/14 similarity is the image-text cosine similarity of the OpenAI model, and the aesthetic score is that of
    the LAION aesthetic predictor. Sources are the registered domains of the image URLs. A stock-image keyword is one of
    ``stock photo'', ``stock image'', ``stock photography'', ``stock illustration'', ``stock vector'', ``stock
    footage'', ``royalty-free'', ``vector illustration'', ``clipart'' or ``clip art''.}}
    \label{tab:appendix_split_stats}
    \rebuttal{
    \begin{tabular}{lccc}
        \toprule
        & LowAlign & MediumAlign & HighAlign \\
        \midrule
        Pairs & 1{,}204 & 1{,}224 & 1{,}229 \\
        PE-Core similarity, mean & 0.198 & 0.250 & 0.296 \\
        CLIP ViT-L/14 similarity, mean & 0.230 & 0.271 & 0.305 \\
        Caption length, median words & 11 & 14 & 15 \\
        Captions with more than one sentence (\%) & 19.1 & 25.6 & 30.5 \\
        Captions with a stock-image keyword (\%) & 5.7 & 8.7 & 13.3 \\
        Captions with a \textless{}PERSON\textgreater{} token (\%) & 29.2 & 25.7 & 22.9 \\
        Image size, median megapixels & 0.48 & 0.51 & 0.58 \\
        Aesthetic score, mean & 5.02 & 5.01 & 4.79 \\
        \midrule
        \multicolumn{4}{l}{\textit{Source (\%)}} \\
        Pinterest & 14.2 & 17.4 & 10.7 \\
        Dreamstime & 12.2 & 12.5 & 12.5 \\
        Slideplayer & 0.5 & 2.5 & 7.8 \\
        Booking.com & 6.1 & 0.8 & 0.2 \\
        \bottomrule
    \end{tabular}}
\end{table}

\subsubsection{\rebuttal{Additional controlled experiments on misaligned data}}
\label{sec:appendix:control_exp_misalign}

\rebuttal{As shown in \autoref{sec:appendix:split_stats}, the alignment splits do not vary the correspondence
alone. To do so, we start from the HighAlign split and shuffle a fixed fraction
$p \in \{0\%, 25\%, 50\%\}$ of its captions among samples. The images and the captions are exactly those
of the original split, and only their pairing is broken, so every other property of the data is
unchanged. All models are trained under the recipe of \autoref{sec:appendix:training_details}, for 50k
steps. \autoref{tab:appendix_shuffled_captions} reports the results.}

\begin{table}[ht]
    \centering
    \caption{\rebuttal{\textbf{Training on the HighAlign split with a fraction $p$ of the captions
    shuffled.} ZS: ImageNet zero-shot top-1. LP: ImageNet linear probe top-1 on the image backbone
    features. Multimodal linear probes with the metrics of \autoref{tab:appendix_mm_per_dataset}. 
    Retrieval: Recall@1 per direction, averaged over MS-COCO and Flickr30k. Best per column and value of $p$ in \textbf{bold}.}}
    \label{tab:appendix_shuffled_captions}
    \begingroup
    \providecolor{ours_blue}{RGB}{232,240,254}
    \providecommand{\oursrow}{\rowcolor{ours_blue}}
    \setlength{\tabcolsep}{4pt}
    \resizebox{\linewidth}{!}{
    \rebuttal{
    \begin{tabular}{llcc cccccc cc}
    \toprule
     & & \multicolumn{2}{c}{ImageNet} & \multicolumn{6}{c}{MM-LP} & \multicolumn{2}{c}{Retrieval} \\
    \cmidrule(lr){3-4}\cmidrule(lr){5-10}\cmidrule(lr){11-12}
    $p$ & Method & ZS & LP & Hateful & MM-IMDB & SNLI-VE & FashionGen & VQAv2 & Avg & i2t & t2i \\
    \midrule
    \multirow{3}{*}{0\%} & CLIP & 14.0 & 48.9 & 55.5 & 35.8 & 56.3 & 95.3 & 51.2 & 58.8 & 20.1 & 13.2 \\
     & CoMM & 17.3 & 66.9 & 55.3 & 44.7 & 56.8 & 95.4 & 52.8 & 61.0 & 19.9 & 12.4 \\
    \oursrow
     & CoMM-VL & \textbf{23.0} & \textbf{69.1} & \textbf{60.2} & \textbf{45.5} & \textbf{57.4} & \textbf{95.8} & \textbf{54.4} & \textbf{62.7} & \textbf{28.1} & \textbf{19.7} \\
     \midrule
     \multirow{3}{*}{25\%} & CLIP & 4.4 & 34.7 & 55.7 & 28.2 & 54.3 & 93.1 & 47.8 & 55.8 & 4.6 & 3.4 \\
     & CoMM & 7.9 & \textbf{62.5} & \textbf{57.3} & \textbf{41.4} & 55.4 & 93.9 & 51.9 & \textbf{60.0} & 6.8 & 3.5 \\
    \oursrow
     & CoMM-VL & \textbf{14.7} & 62.3 & 56.6 & 40.3 & \textbf{55.6} & \textbf{94.8} & 51.9 & 59.8 & \textbf{13.4} & \textbf{9.5} \\
    \midrule
    \multirow{3}{*}{50\%} & CLIP & 1.9 & 28.7 & 58.8 & 23.5 & 52.5 & 91.4 & 46.4 & 54.5 & 2.1 & 1.4 \\
     & CoMM & 3.0 & \textbf{59.2} & \textbf{60.1} & \textbf{39.8} & 54.5 & \textbf{92.9} & \textbf{51.0} & \textbf{59.7} & 2.5 & 1.2 \\
    \oursrow
     & CoMM-VL & \textbf{7.6} & 56.2 & 53.1 & 36.9 & \textbf{54.8} & 92.0 & 50.4 & 57.4 & \textbf{5.9} & \textbf{3.8} \\
    \bottomrule
    \end{tabular}}}
    \endgroup
\end{table}

\rebuttal{The results follow the pattern of the similarity splits: the three methods separate as soon as
captions are shuffled. CLIP degrades sharply: its ImageNet linear probe drops from $48.9$ to $34.7$ with a
quarter of the captions shuffled and to $28.7$ with half of them, and its zero-shot accuracy from $14.0$ to
$4.4$ and $1.9$. CoMM is much less affected, with a linear probe of $62.5$ and $59.2$, and it keeps the best
average on the multimodal probes at both levels ($60.0$ and $59.7$).
\method{} is on par with CoMM at $p=25\%$ ($62.3$ on the linear probe, $59.8$ on the multimodal probes) and
stays within $3.0$ and $2.3$ points of it at $p=50\%$, far above CLIP. It also gives the best zero-shot and
retrieval results of the three methods at both levels of noise: its zero-shot accuracy is $14.7$ at $p=25\%$,
against $7.9$ for CoMM and $4.4$ for CLIP, and $7.6$ at $p=50\%$, against $3.0$ and $1.9$. Since only the
pairing changes in this experiment, degrading the correspondence alone, with every other property held fixed,
is enough to reproduce the differences between methods observed on the splits.}

\rebuttal{The two experiments are complementary: the splits reflect the partial mismatches found in real web
data but vary several properties at once, while shuffling isolates the correspondence, at the cost of a more
extreme form of misalignment.}

\rebuttal{\autoref{tab:splits_commvl} reports the results of \method{} trained on each of the three alignment splits, next to {\small CLIP} and {\small CoMM}, which are discussed in \autoref{sec:exp:main}.}

\begin{table}[ht]
    \centering
    \caption{\rebuttal{\textbf{\method{} on the {\small CC12M} alignment splits.} Models pre-trained for 50k steps on each split. \method{} preserves the robustness of {\small CoMM} to misaligned data on cross-modal and multimodal tasks, and largely preserves it on the visual linear probe. ZS: ImageNet zero-shot top-1. LP: ImageNet linear probe. MM-LP: multimodal linear probe averaged over five tasks, on the concatenated encoder outputs for all models. i2t and t2i: Recall@1 averaged over MS-COCO and Flickr30k. Best per column in \textbf{bold}.}}
    \label{tab:splits_commvl}
    \providecolor{ours_blue}{RGB}{232,240,254}
    \providecommand{\oursrow}{\rowcolor{ours_blue}}
    \setlength{\tabcolsep}{4pt}
    \rebuttal{
    \resizebox{\linewidth}{!}{
    \begin{tabular}{lccccccccccccccc}
        \toprule
        & \multicolumn{3}{c}{ZS} & \multicolumn{3}{c}{LP} & \multicolumn{3}{c}{MM-LP} & \multicolumn{3}{c}{i2t} & \multicolumn{3}{c}{t2i} \\
        \cmidrule(lr){2-4}\cmidrule(lr){5-7}\cmidrule(lr){8-10}\cmidrule(lr){11-13}\cmidrule(lr){14-16}
        Method & Low & Med. & High & Low & Med. & High & Low & Med. & High & Low & Med. & High & Low & Med. & High \\
        \midrule
        CLIP & 8.6 & 14.2 & 14.0 & 39.9 & 46.2 & 48.9 & 56.1 & 57.6 & 58.8 & 5.1 & 12.2 & 20.1 & 3.7 & 8.4 & 13.2 \\
        CoMM & \textbf{18.3} & \textbf{25.4} & 17.3 & \textbf{66.1} & \textbf{68.9} & 66.9 & 59.6 & 61.5 & 61.0 & 8.8 & 17.6 & 19.9 & 6.5 & 12.2 & 12.4 \\
        \oursrow
        \method{} & 17.4 & 25.3 & \textbf{23.0} & 60.8 & 68.8 & \textbf{69.1} & \textbf{59.8} & \textbf{61.8} & \textbf{62.7} & \textbf{10.4} & \textbf{21.3} & \textbf{28.1} & \textbf{7.1} & \textbf{15.4} & \textbf{19.7} \\
        \bottomrule
    \end{tabular}}}
\end{table}

\subsubsection{CLIP and \method{} at approximately matched parameter count}
\label{sec:appendix:param_matched}

\begin{table}[h!]
    \centering
    \caption{\textbf{A deeper {\small CLIP} against \method{} on {\small LAION-COCO}.} Columns as in
    \autoref{tab:pretrain_cc12m_laion_coco}, \rebuttal{except retrieval, averaged over MS-COCO and Flickr30k;} best in \textbf{bold}.}
    \label{tab:appendix_param_matched}
    \begingroup
    \providecolor{ours_blue}{RGB}{232,240,254}
    \providecommand{\oursrow}{\rowcolor{ours_blue}}
    \small
    \begin{tabular}{lccccccc}
        \toprule
        & \multicolumn{3}{c}{Zero-shot} & LP & MM-LP & \multicolumn{2}{c}{Retrieval} \\
        \cmidrule(lr){2-4}\cmidrule(lr){5-5}\cmidrule(lr){6-6}\cmidrule(lr){7-8}
        Method & {\small IN-1k} & {\small IN-var} & {\small FG} & {\small top-1} & {\small avg} & {\small i2t} & {\small t2i} \\
        \midrule
        CLIP + 2 blocks & 57.4 & 54.8 & 61.4 & 75.5 & 66.6 & 64.0 & 46.5 \\
        \oursrow
        \method{} & \textbf{59.0} & \textbf{58.1} & \textbf{62.3} & \textbf{75.7} & \textbf{67.0} & \textbf{65.6} & \textbf{47.8} \\
        \bottomrule
    \end{tabular}
    \endgroup
\end{table}

\method{} adds a fusion module on top of the two {\small CLIP} towers, so part of its advantage over {\small CLIP}
could come from the extra parameters rather than from where the alignment loss is applied. We
therefore train a deeper {\small CLIP}, with one additional transformer block in the vision tower and one in
the text tower, under the same recipe and for the same 100k steps on {\small LAION-COCO}. The two blocks add
$10.2$M parameters to {\small CLIP}'s $149.6$M, more than the $7.0$M of \method{}'s fusion module, so the
control is not the smaller model. \autoref{tab:appendix_param_matched} reports both. The extra depth
buys {\small CLIP} little: against the {\small CLIP} row of \autoref{tab:pretrain_cc12m_laion_coco} it gains $0.3$
points of ImageNet zero-shot accuracy and $0.1$ on the multimodal probe, and it loses $0.2$ on
fine-grained zero-shot. \method{} leads it on all seven metrics, by $1.6$ points on ImageNet
zero-shot, $3.3$ under distribution shift and $1.6$ on image-to-text retrieval. Capacity therefore
does not account for the gap.

\subsubsection{\rebuttal{Ablation on the representation readout}}
\label{sec:appendix:ablation_readout}

\rebuttal{In the main experiments on LAION-COCO, we evaluate CoMM’s visual representation on the native CLS token against CoMM-VL's representation in the fused space. In~\autoref{tab:laion_lp}, we show that this is the best setting for both models: CoMM's native CLS token outperforms its fused visual representation by 4.6\% on ImageNet, and CoMM-VL's fused representation outperforms its native counterpart by 19.1\%. Interestingly, the native CLS readout is higher-dimensional than the fused CLS (768-d vs. 512-d), and yet CoMM-VL outperforms CoMM on the latter. It is also reassuring that the fused space contains higher-quality features for CoMM-VL, since the model has been optimized in this space.}

\begin{table}[ht]
    \centering
    \caption{\rebuttal{\textbf{ImageNet linear probe (top-1 accuracy) on LAION-COCO under three readouts.} Native CLS is the 768-d pre-projection backbone token; mean-pooled patches is the average of the backbone's 768-d patch tokens after its final LayerNorm, CLS excluded; fused is the 512-d $z_I^M$. Bold marks the cell reported in \autoref{tab:pretrain_cc12m_laion_coco}.}}
    \label{tab:laion_lp}
    \rebuttal{
    \begin{tabular}{lccc}
    \toprule
    Model & Native CLS & Mean-pooled patches & Fused $z_I^M$ \\
    \midrule
    {\small CLIP}    & \textbf{75.0} & 68.8 & -- \\
    {\small CoMM}    & \textbf{73.7} & 66.5 & 69.1 \\
    {\small\method{}} & 56.6 & 69.2 & \textbf{75.7} \\
    \bottomrule
    \end{tabular}}
\end{table}

\rebuttal{\autoref{tab:laion_lp} also reports a linear probe on the mean-pooled patch tokens of the backbone, a
native readout that does not depend on the CLS token. On this readout, \method{} reaches $69.2\%$, above both
{\small CoMM} ($66.5\%$) and {\small CLIP} ($68.8\%$), which shows that its backbone features are not degraded: its
low accuracy on the native CLS token ($56.6\%$) only reflects that this token is not trained when unpooled tokens
are fused.}

\rebuttal{\autoref{tab:laion_mm} gives the same comparison for the multimodal probe, between the concatenation of the
image and text encoder outputs taken before the fusion module and the fused representation. \method{} benefits from
the fused readout ($+3.0$ points on average), since its concatenated readout goes through the backbone CLS token,
while {\small CoMM} performs similarly with both readouts ($67.2$ and $67.5$). Whatever the readout of {\small CoMM},
\method{} stays within $0.5$ points of it.}

\begin{table}[ht]
    \centering
    \caption{\rebuttal{\textbf{Multimodal linear probes on LAION-COCO under two readouts.} Per-task scores at 100k
    steps: macro-F1 on MM-IMDb, AUROC on Hateful Memes, accuracy on SNLI-VE, VQAv2 and Fashion-Gen. Concat is the
    concatenation of the pooled backbone features taken before the fusion module ($768+512$-d), and fused is the
    $512$-d output of the fusion module. Bold marks the average reported in
    \autoref{tab:pretrain_cc12m_laion_coco}.}}
    \label{tab:laion_mm}
    \rebuttal{
    \resizebox{\linewidth}{!}{
    \begin{tabular}{llcccccc}
    \toprule
    Model & Readout & MM-IMDb & Hateful Memes & SNLI-VE & VQAv2 & Fashion-Gen & Avg \\
    \midrule
    {\small CoMM}    & concat & 55.7 & 66.2 & 61.0 & 55.4 & 97.6 & \textbf{67.2} \\
    {\small CoMM}    & fused  & 56.2 & 69.0 & 62.0 & 53.4 & 97.0 & 67.5 \\
    {\small\method{}} & concat & 50.5 & 61.4 & 60.3 & 51.6 & 96.1 & 64.0 \\
    {\small\method{}} & fused  & 54.6 & 65.5 & 62.3 & 55.4 & 97.1 & \textbf{67.0} \\
    \bottomrule
    \end{tabular}}}
\end{table}

\subsubsection{\rebuttal{Ablation on the architecture}}
\label{sec:appendix:ablation_architecture}

\begin{table}[ht]
    \centering
    \caption{\rebuttal{\textbf{Fusion input and text masking ablation on LAION-COCO.} CoMM and CoMM-VL with a 1-layer fusion module, trained for 20k steps. Zero-shot: ImageNet-1k top-1. i2t R@1: image-to-text Recall@1 averaged over MS-COCO and Flickr30k. MM-LP: multimodal linear probe averaged over four tasks (Hateful Memes, MM-IMDb, SNLI-VE, Fashion-Gen), fused readout.}}
    \label{tab:ablation_loss_tokens}
    \begingroup
    \setlength{\tabcolsep}{6pt}
    \rebuttal{
    \begin{tabular}{lllccc}
        \toprule
        Method & Fusion input & Text masking & Zero-shot & i2t R@1 & MM-LP \\
        \midrule
        CoMM & pooled & $p=0.15$ & 25.5 & 19.6 & \textbf{69.6} \\
        CoMM & pooled & $p=0$ & \textbf{31.6} & \textbf{30.7} & 68.4 \\
        CoMM & unpooled & $p=0.15$ & 26.6 & 22.5 & 68.7 \\
        CoMM & unpooled & $p=0$ & 29.7 & 28.4 & 68.7 \\
        \midrule
        CoMM-VL & pooled & $p=0.15$ & 37.1 & 41.3 & \textbf{68.8} \\
        CoMM-VL & pooled & $p=0$ & 39.1 & 43.1 & 68.6 \\
        CoMM-VL & unpooled & $p=0.15$ & 39.5 & 46.5 & 68.4 \\
        CoMM-VL & unpooled & $p=0$ & \textbf{40.0} & \textbf{48.4} & 68.6 \\
        \bottomrule
    \end{tabular}
    }
    \endgroup
\end{table}

\rebuttal{In our main experiments on LAION-COCO, we use a fusion on pooled tokens for CoMM and a fusion on unpooled tokens for CoMM-VL. We also set the text masking probability $p=15\%$ for CoMM and $p=0\%$ for CoMM-VL. We ablate these choices in~\autoref{tab:ablation_loss_tokens}.}

\rebuttal{CoMM-VL consistently outperforms CoMM with both fusion inputs (+7.5 and +10.3 zero-shot points), while the fusion input changes either model by less than 2 points. This confirms that the performance gains cannot be attributed to the use of unpooled tokens alone. The same holds at the full 100k-step schedule, where adding the alignment loss to the unpooled model raises zero-shot accuracy from 43.1 to 58.1.}

\rebuttal{Removing text masking improves both models on zero-shot and retrieval, yet CoMM without masking remains far below CoMM-VL (31.6 vs.\ 39.1 zero-shot). We kept the original masked recipe for CoMM, which gives its best multimodal probe.}

\rebuttal{Attention normalization is required for {\small CoMM} with unpooled tokens, as its training otherwise
collapses to chance accuracy. \method{} does not collapse without it ($39.5\%$ zero-shot accuracy after 20k steps),
but we enable it for all unpooled models so that both methods share the same architecture.}

\rebuttal{\autoref{tab:appendix_ablation_depth} ablates the depth of the fusion encoder on {\small LAION-COCO}, and complements Table~\ref{tab:ablation} on {\small CC12M}. A second fusion layer brings a small gain to both models on zero-shot and retrieval (+1.2 and +1.7 zero-shot points), and it does not close the gap between them: \method{} with one layer remains 13.3 zero-shot points above {\small CoMM} with two. At the full 100k-step schedule, the second layer raises the zero-shot accuracy of \method{} from 58.1 to 59.0. On {\small CC12M}, the second layer improves the zero-shot accuracy of {\small CoMM} (33.6 to 35.1) but lowers its linear and multimodal probes, while \method{} is stable across depths. We therefore keep the single fusion layer of the original recipe for {\small CoMM}, and use two layers for \method{}.}

\begin{table}[ht]
    \centering
    \caption{\rebuttal{\textbf{Fusion depth ablation on LAION-COCO.} {\small CoMM} (pooled tokens, text masking) and \method{} (unpooled tokens, no text masking) with a 1- or 2-layer fusion module, trained for 20k steps. Zero-shot: ImageNet-1k top-1. i2t R@1: image-to-text Recall@1 averaged over MS-COCO and Flickr30k. MM-LP: multimodal linear probe averaged over four tasks (Hateful Memes, MM-IMDb, SNLI-VE, Fashion-Gen), fused readout.}}
    \label{tab:appendix_ablation_depth}
    \begingroup
    \setlength{\tabcolsep}{6pt}
    \rebuttal{
    \begin{tabular}{lcccc}
        \toprule
        Method & Fusion layers & Zero-shot & i2t R@1 & MM-LP \\
        \midrule
        CoMM & 1 & 25.5 & 19.6 & 69.6 \\
        CoMM & 2 & 26.7 & 21.4 & 69.6 \\
        \midrule
        CoMM-VL & 1 & 40.0 & 48.4 & 68.6 \\
        CoMM-VL & 2 & 41.7 & 49.7 & 69.1 \\
        \bottomrule
    \end{tabular}
    }
    \endgroup
\end{table}

\subsubsection{\rebuttal{Image-text retrieval robustness on RoCOCO}}
\label{sec:appendix:rococo-results}

\begin{table*}[thb]
    \centering
    \caption{\rebuttal{\textbf{{\small RoCOCO} retrieval robustness.} Recall@$1$ on the original {\small MS-COCO} 5k test set and under altered-caption (i2t) and altered-image (t2i) variants. The altered-caption gallery includes 25,000 additional captions, while the altered-image gallery includes 5,000 additional images (mean over three seeds). The avg columns average the four altered-caption variants and the two altered-image variants. Best per column and panel in \textbf{bold}, second \underline{underlined}.}}
    \label{tab:rebuttal_rococo}
    \begingroup
    \providecolor{ours_blue}{RGB}{232,240,254}
    \providecommand{\oursrow}{\rowcolor{ours_blue}}
    \setlength{\tabcolsep}{8pt}
    \resizebox{\linewidth}{!}{
    \rebuttal{
    \begin{tabular}{lcccccccccc}
        \toprule
        \multirow{2}{*}{Method}
        & \multicolumn{1}{c}{Original}
        & \multicolumn{5}{c}{Altered captions (i2t)}
        & \multicolumn{1}{c}{Original}
        & \multicolumn{3}{c}{Altered images (t2i)} \\
        \cmidrule(lr){2-2}
        \cmidrule(lr){3-7}
        \cmidrule(lr){8-8}
        \cmidrule(lr){9-11}
        & {\small i2t}
        & {\small random word}
        & {\small same concept}
        & {\small diff. concept}
        & {\small danger}
        & {\small avg}
        & {\small t2i}
        & {\small mixup 0.9}
        & {\small patch 0.9}
        & {\small avg} \\
        \midrule
        \multicolumn{11}{l}{\emph{{\small CC12M}, 50k steps}} \\
        CLIP & 22.9 & 14.7 & 14.5 & 15.3 & 15.7 & 15.0 & 15.0 & 8.6 & 9.3 & 8.9 \\
        CLIP$^\dagger$ & 29.4 & 20.2 & 20.8 & 20.6 & 20.2 & 20.5 & 20.7 & 13.1 & 14.1 & 13.6 \\
        SigLIP & 20.9 & 12.5 & 13.3 & 13.0 & 14.9 & 13.4 & 13.5 & 7.5 & 8.2 & 7.8 \\
        SLIP & 32.5 & 22.0 & 22.6 & 22.4 & 22.1 & 22.3 & 21.3 & 12.2 & 13.9 & 13.1 \\
        TIPS & \underline{35.2} & \underline{24.1} & \underline{24.2} & \underline{24.3} & \underline{24.7} & \underline{24.3} & \underline{23.9} & \underline{13.5} & \underline{15.3} & \underline{14.4} \\
        CoMM & 23.1 & 14.5 & 15.4 & 15.5 & 15.5 & 15.2 & 16.5 & 7.5 & 8.0 & 7.7 \\
        \oursrow
        \method{} & \textbf{37.7} & \textbf{25.7} & \textbf{26.7} & \textbf{26.8} & \textbf{26.9} & \textbf{26.5} & \textbf{26.2} & \textbf{15.8} & \textbf{17.0} & \textbf{16.4} \\
        \midrule
        \multicolumn{11}{l}{\emph{{\small LAION-COCO}, 100k steps}} \\
        CLIP & 49.6 & 35.6 & 37.1 & 37.9 & 37.1 & 36.9 & 33.2 & 19.3 & 23.1 & 21.2 \\
        SigLIP & 50.7 & 34.0 & 36.4 & 36.0 & 37.1 & 35.9 & 34.1 & 19.9 & 23.6 & 21.8 \\
        SLIP & 50.5 & \textbf{38.2} & \underline{38.9} & \underline{38.9} & 37.6 & \underline{38.4} & 32.8 & \underline{20.4} & 24.2 & 22.3 \\
        TIPS & \textbf{52.0} & \underline{37.8} & \textbf{40.2} & \textbf{40.0} & \textbf{42.4} & \textbf{40.1} & \textbf{35.0} & 20.2 & \underline{24.8} & \underline{22.5} \\
        CoMM & 29.1 & 20.1 & 21.5 & 21.3 & 23.4 & 21.6 & 17.9 & 8.2 & 10.8 & 9.5 \\
        \oursrow
        \method{} & \textbf{52.0} & 34.9 & 37.1 & 36.4 & \underline{39.0} & 36.9 & \underline{34.8} & \textbf{22.0} & \textbf{25.1} & \textbf{23.5} \\
        \bottomrule
    \end{tabular}}
    }
    \endgroup
\end{table*}

\rebuttal{To further evaluate the sensitivity of \method{} to imperfect image-text correspondence, we conduct retrieval experiments on {\small RoCOCO}, which introduces controlled perturbations to the original {\small MS-COCO} retrieval benchmark. We consider two settings: (i) altered-caption retrieval (i2t), where the gallery is augmented with 25,000 modified captions corresponding to four perturbation types (random word, same concept, different concept, and danger), and (ii) altered-image retrieval (t2i), where 5,000 modified images are added to the gallery using mixup and patch perturbations at severity 0.9. We report Recall@1, averaging over three seeds for altered-image retrieval.}

\rebuttal{On {\small CC12M}, \method{} achieves the highest Recall@1 on all four altered-caption variants. It also consistently outperforms all baselines on altered-image retrieval, reaching 15.8 and 17.0 Recall@1 on mixup and patch perturbations, respectively, compared with 13.5 and 15.3 for {\small TIPS}.}

\rebuttal{At {\small LAION-COCO} scale, the results are more nuanced. On altered captions, {\small SLIP} achieves the highest Recall@1 on random-word substitutions, while {\small TIPS} leads on the remaining three variants. \method{} trails the best-performing model by 1.6 to 3.3 points across these perturbations. However, it achieves the best performance on both altered-image variants, with 22.0 Recall@1 on mixup and 25.1 on patch perturbations.}

\rebuttal{Overall, these results show that \method{} maintains competitive retrieval performance under caption perturbations and consistently achieves the highest absolute Recall@1 under image perturbations across both pretraining settings. However, its relative degradation under caption perturbations is not systematically lower than that of the baselines, suggesting that the benefits of multimodal representation learning do not translate uniformly across all forms of retrieval perturbation.}

\end{document}